\documentclass[letterpaper]{article} 
\usepackage{aaai2027}  
\usepackage[hyphens]{url}  
\usepackage{graphicx} 
\usepackage{natbib}  
\usepackage{caption} 
\usepackage{algorithm}
\usepackage{algorithmic}

\usepackage{newfloat}
\usepackage{listings}
\DeclareCaptionStyle{ruled}{labelfont=normalfont,labelsep=colon,strut=off} 
\floatstyle{ruled}
\newfloat{listing}{tb}{lst}{}
\floatname{listing}{Listing}

\usepackage{booktabs}

\usepackage{amsmath,amssymb,amsfonts,dsfont,bm,pifont}
\usepackage{multirow}
\usepackage{autobreak}
\usepackage{enumitem}
\usepackage{subcaption}
\usepackage{xcolor}
\usepackage{placeins}
\usepackage{adjustbox}
\usepackage{tabularx}
\usepackage{makecell}
\usepackage{microtype}
\usepackage{pdfpages}
\newcommand{\cmark}{\ding{51}}%
\AtEndPreamble{
    \usepackage[capitalize]{cleveref}
    \crefname{section}{Sec.}{Secs.}
    \Crefname{section}{Section}{Sections}
    \crefname{table}{Tab.}{Tabs.}
    \Crefname{table}{Table}{Tables}
}

\title{CollaSpace: Consistency-Aware Space Collaboration for Contrastive Semi-Supervised Medical Image Segmentation}
\author{
    Qianying Liu\equalcontrib\textsuperscript{\rm 1,2}, Zhuo He\equalcontrib\textsuperscript{\rm 2}, Nanqing Guo\textsuperscript{\rm 3}, Zhongfei Qing\textsuperscript{\rm 4}, Wanxuan Ru\textsuperscript{\rm 5}, Xiaojian Yuan\textsuperscript{\rm 5},\\ 
    Yiran Guo\textsuperscript{\rm 6}, Yu Lu\corresponding\textsuperscript{\rm 1,7}, Paul Henderson\corresponding\textsuperscript{\rm 2}
}
\affiliations{
    \textsuperscript{\rm 1}Shenzhen Technology University\quad
    \textsuperscript{\rm 2}University of Glasgow\quad
    \textsuperscript{\rm 3}Shenzhen University\quad
    \textsuperscript{\rm 4}Independent Researcher\quad\\
    \textsuperscript{\rm 5}University of Science and Technology of China\quad
    \textsuperscript{\rm 6}Polytechnic Institute of Milan\quad
    \textsuperscript{\rm 7}University of Auckland\\

}

\usepackage{etoolbox}

\makeatletter
\patchcmd{\@maketitle}
{\footnote{Corresponding author\ifaaai@corrmulti{s}\fi.}}
{\footnote{Corresponding author\ifaaai@corrmulti{s}\fi:
\textnormal{lvyu@sztu.edu.cn},
\textnormal{paul.henderson@\allowbreak{}glasgow.ac.uk}.}}{}{}
\makeatother

\begin{document}

\maketitle

\begin{abstract}
Recent advances in Semi-Supervised Semantic Segmentation~(S4) combine ideas from consistency regularization, pseudo-labeling, and contrastive learning, but still struggle in scenarios of extreme data scarcity, e.g.,~1$\%$ labeled data. 
This is primarily because existing methods rely on instantaneous quality indicators, such as one-time logit confidence or logit-representation consistency, to select unlabeled samples for training. These indicators are inadequate for assessing the model’s dynamic state and often fail to identify reliable samples, especially during the highly noisy early stages of training. It leads to low utilization of unlabeled data and noisy pseudo-label propagation.
We propose CollaSpace, an S4 framework that mitigates these issues by fusing information from logits and internal representations to improve the quality-quantity trade-off of pseudo-labels. At its core, a novel indicator called Consistency Count (CC) tracks each pixel's logit-representation consistency over time, providing a robust way to discover useful unlabeled pixels even in noisy conditions. 
Based on CC and confidence measures, we dynamically partition the unlabeled pixels into easy, ambiguous, and hard subsets. Ambiguous pixels, often discarded by prior methods, are refined using information from both supervision sources.
Extensive experiments show state-of-the-art results on three medical benchmarks in low-label regimes, with effective transfer to natural image and remote-sensing benchmarks.
\end{abstract}

\begin{links}
    \link{Code}{https://github.com/kathyliu579/CollaSpace}
\end{links}

\section{Introduction}

Semantic segmentation is a foundational task in medical image analysis, enabling numerous clinical applications including automated diagnostics, dynamic disease monitoring, and virtual-reality treatment planning  \cite{chen2020deep}. 
However, fully supervised methods demand large numbers of expert annotations, which are costly and time-consuming to obtain. \textit{Semi-Supervised Semantic Segmentation} (S4) alleviates this need for annotation by leveraging a large set of unlabeled images alongside a smaller set of labeled images. 

\begin{figure}[!t]
\centering
\includegraphics[width=\linewidth]{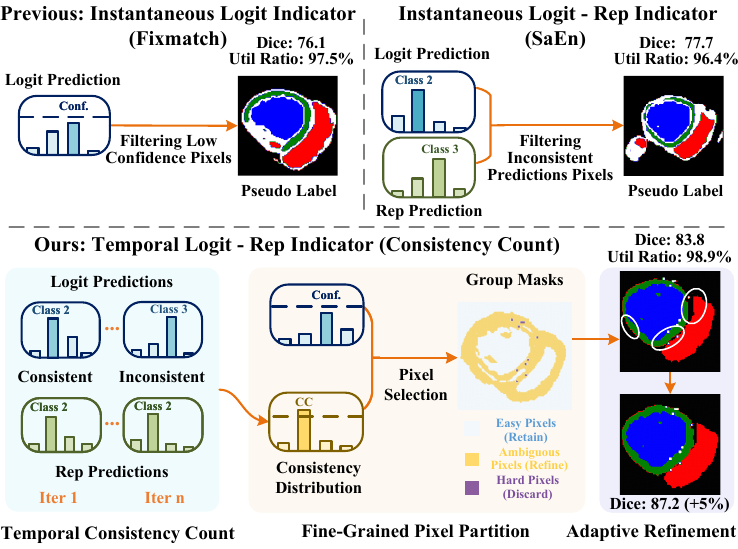}
\caption{Comparison between static and temporal quality indicators.
\textbf{Top:} Existing methods rely on single-iteration confidence or consistency, discarding uncertain samples.
\textbf{Bottom:} Ours accumulates temporal consistency to get \textit{consistency count}, divides pixels into easy, ambiguous, and hard groups, and refines ambiguous pixels for reliable pseudo-labels.}
\label{fig:motivation}
\end{figure}

Many recent S4 methods use predicted logits from a partially-trained model as a pseudo-supervision signal to extract useful information from unlabeled images during training.
This may be via pseudo-labeling \cite{tarvainen2017mean, olsson2021classmix, french2019semi}, consistency regularization \cite{fan2022ucc, ouali2020semi, peng2020deep}, or both \cite{sohn2020fixmatch, chen2021semi, luo2022,cheng2025cgmatch}, sometimes with a contrastive loss \cite{Wu2022Cross,zhao2023rcps,wang2023space,Chaitanya2023,liu2024certainty,liu2024learning}.
A major challenge in both consistency regularization and pseudo-labeling is the occurrence of noisy pseudo-labels, particularly in the early stages of training; this can lead to instability, and overfitting to incorrect semantic information.

To mitigate inaccurate pseudo-labels, many methods employ an indicator-based strategy to select high-quality samples for training \cite{sohn2020fixmatch, rizve2021defense,sosea2023marginmatch,cheng2025cgmatch}. Two representative approaches are shown in the top part of Figure~\ref{fig:motivation}.
FixMatch \cite{sohn2020fixmatch} imposes a fixed threshold on confidence (e.g.~the maximum class probability), only using high-confidence samples for pseudo-supervision. SaEn \cite{wang2023space} selects samples where predictions from both the logit and a contrastive learning-based representation agree and exceed a fixed confidence threshold, which avoids the confirmation bias that can arise when learning only from logits.
Unfortunately, these methods consider only instantaneous indicators and ignore the model’s evolution during training. This leads to two issues: (i) the elimination of large portions of unlabeled data, including ambiguous yet informative regions; (ii) a biased learning process that focuses only on the ``easiest'' samples, leaving harder regions unexploited and perpetuating noise from incorrect pseudo-labels. In ultra-low-annotation regimes (e.g.,~a single annotated volume), this markedly degrades segmentation accuracy and generalization. While prior work has shown that low-confidence samples can provide useful learning signals \cite{li2020dividemix, swayamdipta2020dataset}, a central challenge remains: identifying which of these samples are informative and leveraging them effectively while resisting the influence of noise.

To solve these issues, we present \textit{CollaSpace}, an S4 framework that jointly leverages semantic information in logits and feature representations through three core components: a temporal consistency count strategy, fine-grained pixel selection, and ambiguous refinement (see the lower part of Figure~\ref{fig:motivation}).
Our key insight is that long-term cross-space consistency provides a more robust signal than instantaneous indicators for assessing pixel reliability; leveraging this information lets us identify and refine ambiguous yet informative pixels (e.g.,~the border between different objects).

We introduce three technical contributions.
First, we design a novel indicator called \textbf{Consistency Count (CC)}.
Using this, we define potentially valuable "ambiguous" samples as those with low confidence yet high temporal consistency, reflecting both their stable structural information and the principle from dataset cartography \cite{swayamdipta2020dataset} that values long-term learnability.
Second, a \textbf{Dual-space Fine-grained Selection (DFS)} strategy dynamically groups unlabeled pixels into easy, ambiguous and hard sets at each training step. 
Third, ambiguous pixels are improved through \textbf{Dual-space Adaptive Refinement (DARE)} by fusing confidence-based structural (representation) and semantic (logit) cues.

Experiments on ACDC, Synapse and BraTS2019 show that CollaSpace achieves new state-of-the-art (SOTA) under differing supervision. Notably, on ACDC with only 1.4$\%$ labels, it surpasses the prior SOTA by 1.8$\%$ in Dice — a massive +38.3$\%$ Dice over the vanilla baseline.
Moreover, CollaSpace generalizes effectively to other domains, achieving strong results on natural image and remote-sensing benchmarks.



\section{Related Work}
\label{sec:related}

\paragraph{Semi-supervised semantic segmentation.}
Common S4 approaches include consistency regularization \cite{liu2022perturbed,yang2023revisiting,zhao2023augmentation}, pseudo-labeling \cite{ke2022three, ghamsarian2023domain} and adversarial training \cite{miyato2018virtual}. Consistency regularization encourages models to produce consistent predictions under perturbations such as augmentations \cite{zhao2023augmentation,bai2023bidirectional}, and different networks \cite{chen2021semi, luo2022}. Pseudo-labeling \cite{lee2013pseudo} generate supervisory signals based on model predictions, iteratively refining these signals.
A major challenge in both consistency regularization and pseudo-labeling is the generation of noisy pseudo-labels, especially during early training. Various works try to refine pseudo-labels \cite{rizve2021defense, sohn2020fixmatch,liu2024learning} or increase the utilization ratio of unlabeled data \cite{chen2023softmatch, sosea2023marginmatch}.
While SaEn \cite{wang2023space} further improves pseudo-label quality by considering predictions from representations and logits, its reliance on one-time agreement causes it to discard potentially informative yet inconsistent pixels. Our work, in contrast, focuses on actively refining these ambiguous pseudo-labels.

\paragraph{Quality-aware pseudo-label learning.}
Confidence-based thresholding \cite{sohn2020fixmatch, wang2022debiased} has been widely adopted in pseudo-label learning as an important way to extract reliable supervision from unlabeled data. Early methods like FixMatch \cite{sohn2020fixmatch} use a fixed threshold to retain only the model's most confident predictions, which limits the utilization of unlabeled data. 
To address this, some studies \cite{xu2021dash,zhang2021flexmatch,berthelot2021adamatch,wang2022freematch, sosea2023marginmatch} have introduced dynamic thresholds to better adapt to the varying confidence levels of different samples. 
Nevertheless, confidence alone does not adequately capture the quality of predictions throughout training. To mitigate this, recent methods \cite{nassar2021all, rizve2021defense} introduce additional selection strategies beyond momentary confidence. For instance, CGMatch \cite{cheng2025cgmatch} proposes the Count-Gap metric to group pseudo-labels and assess their quality over time. 
However, as CGMatch operates solely on logits, it cannot leverage cross-space discrepancies to measure pseudo-label reliability.
In contrast, our approach measures long-term consistency in both representation and logit spaces, giving a more robust measure of reliability.

\paragraph{Prototype-based contrastive learning.}
Contrastive learning \cite{chen2020simple, tian2021understanding} is a self-supervised paradigm that constructs discriminative representations. In S4, this concept has evolved from pixel-level \cite{liu2024certainty, liu2024learning} or region-level \cite{Liu_2023_BMVC} contrasts to more structured prototype-based approaches \cite{wu2023federated, yuan2024effective,nassar2023protocon} which lean on  prototypes for each class.
However, the prevailing single-prototype assumption \cite{wu2023federated, yuan2024effective,nassar2023protocon} limits the capacity to capture intra-class variability inherent in medical imaging \cite{xu2022semi}, where anatomy varies with organ deformation, patient age, or pathological state. 
To address this, our method instead constructs multiple prototypes per class by partitioning samples based on multiple confidence thresholds, yielding a fine-grained and structure-aware partitioning of the representation space. 

\begin{figure*}[t]
\begin{center}
\includegraphics[width=0.8\linewidth]{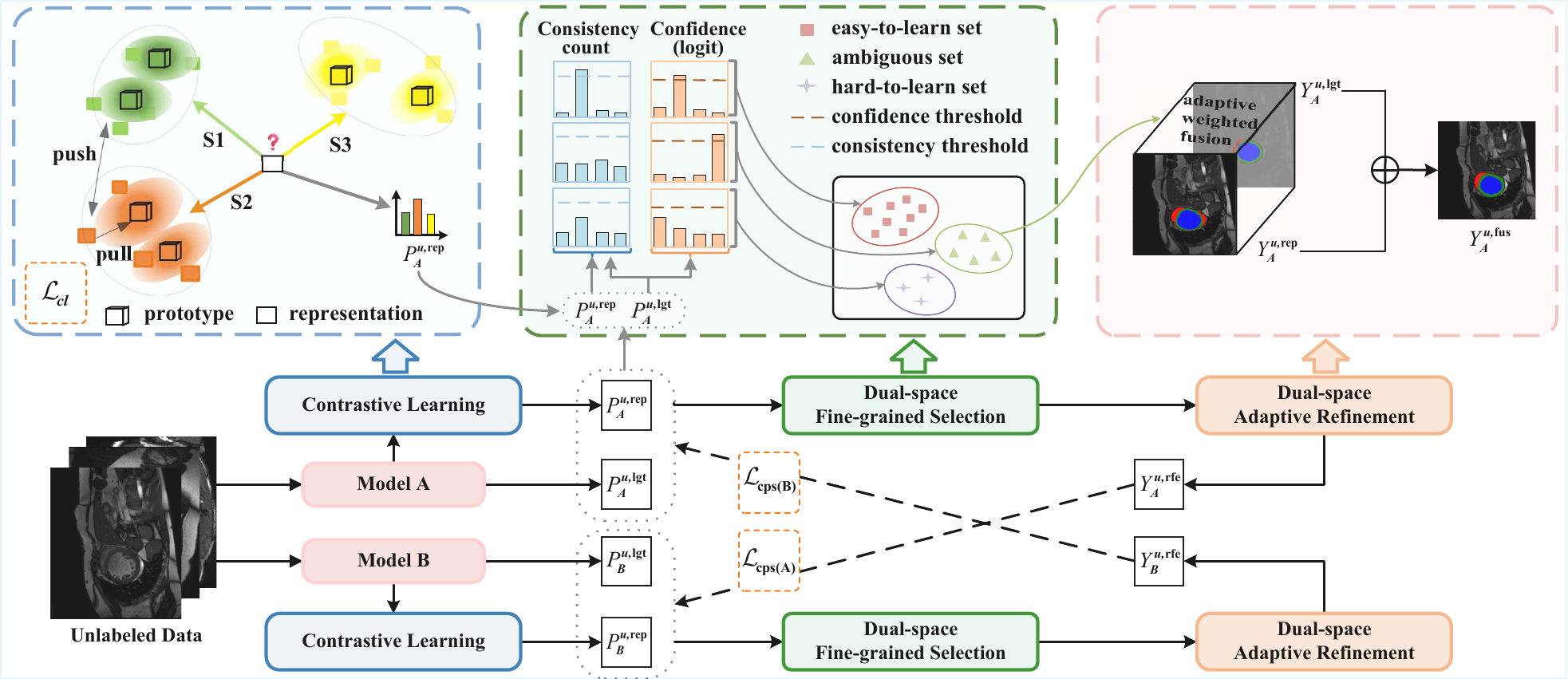}
\end{center}
\vspace{-10pt}
\caption{Our proposed framework \textit{CollaSpace}: Two student models $A$ \& $B$ generate logit predictions $P^\text{lgt}$ and representation-space predictions $P^\text{rep}$ on unlabeled data (blue dashed box). A fine-grained dynamic selection strategy (green dashed box) uses logit confidence and Consistency Count to divide pixels into easy, ambiguous, and hard subsets. Ambiguous pixels are refined by combining both spaces (orange dashed box), and cross pseudo-supervision losses (black dashed arrows) are applied to the final pseudo-labels $Y^\text{rfe}$ containing easy and refined ambiguous predictions.}
\label{fig:framework}
\end{figure*}

\section{Method}
Our goal is to learn an accurate semantic segmentation model using a small set of labeled data \(D_l = \{(x_i^l, y_i^l)\}_{i=1}^K\) and a large set of unlabeled data \(D_u = \{x_j^u\}_{j=1}^M\) (\(M \gg K\)), where $x_i^l, x_i^u \in \mathbb{R}^{H \times W \times 3}$ and $y_i^l \in \{0,1\}^{H \times W \times |\mathcal{C}|}$ with the height $H$, width $W$, and the set of classes $\mathcal{C}$.
This section outlines our baseline dual-student framework and the key limitations we aim to mitigate.
We then present our main technical contributions:
we begin by obtaining pseudo-labels from representations; then select informative unlabeled pixels using our CC indicator; refine ambiguous pixels using a dual-space strategy; finally formulate the total training objectives.

\subsection{Preliminaries: Student-Student Learning}
\label{subsec:method-prelim}

We adopt a student-student framework (Figure~\ref{fig:framework}) combining cross-pseudo supervision (CPS) with contrastive learning, following \cite{luo2022, Liu_2023_BMVC}. Each student has a feature extractor $E_*(\cdot)$ and a segmentation head $C_*(\cdot)$, where $*$ denotes model $A$ or $B$. 
The training loss is $\mathcal{L} = \mathcal{L}_{sup} + w \mathcal{L}_{cps}$, where $w$ is a weighting factor, and the supervised loss $\mathcal{L}_{\text{sup}} = \mathcal{L}_{\text{dice}}(P^l_*, Y^l) + \mathcal{L}_{\text{ce}}(P^l_*, Y^l)$ combines Dice and cross-entropy on a batch of images $X^l$ and ground-truth labels $Y^l$ from $D_l$ \cite{Liu_2023_BMVC, bai2023bidirectional};
$P^l_* = C_*(E_*(X^l))$ are predicted class probability maps.
The unsupervised loss $\mathcal{L}_{cps}$ \cite{chen2021semi} encourages consistency by having each student learn from the other's predictions on $X^{u} \subset D_u$. For student $A$, the loss is: 
{\small
\begin{equation}
\label{CPS}
\mathcal{L}_{\text{cps (A)}} = \mathcal{L}_{\text{dice}}\left(P^{u,\text{lgt}}_{A}, Y^{u,\text{lgt}}_{B}\right).
\end{equation}%
}%
Here pseudo-labels $Y^{u,\text{lgt}}_{B}=\arg\max\limits_{c\in \mathcal{C}}\left( P^{u,\text{lgt}}_{B}\right)$ are generated from model $B$'s logits, with gradients detached. The process is symmetrical for training model $B$.

Following recent works \cite{Liu_2023_BMVC, liu2024learning}, we incorporate supervised pixel-wise contrastive learning to learn discriminative feature representations. For each student model, a projection head $H_*$ maps the encoder features $E_*(X)$ into a shared representation space, yielding representations $Z_*=H_*(E_*(X))$.
We combine these into a representation batch $Z = Z_{A} \cup Z_{B}$, and use $z_i^c$ to denote the $i$\textsuperscript{th} pixel representation belonging to class $c$ in $Z$.
The contrastive loss pulls representation $z_{i}$ towards its centroid of its corresponding class (the positive), and pushes it away from negatives of other classes $z^{\mathcal{C} \setminus c}_i$. It is guided by a combination of ground-truth labels $y_i^l$ and pseudo-labels $y_i^{u,\text{lgt}}$ from logits.
Importantly, the pseudo-label selection in cross-teaching (via $\mathcal{L}_{cps}$) and contrastive learning is based solely on a confidence threshold $\tau$. An unlabeled pixel $u_i$ is only selected for training if its confidence satisfies $\max(p_i^{u,\text{lgt}}) > \tau$.

\paragraph{Discussion.} The above baseline framework raises two key issues: (i) how to reliably identify valuable unlabeled pixels; (ii) how to effectively make use of the low confidence ones rather than discarding them. Addressing these is crucial for improving pseudo-label quality-quantity trade-off and preventing performance degradation under limited supervision.


\subsection{Supervision from Representation Space}
\label{subsec:method-sup-repr-space}

In addition to $y^{u,\text{lgt}}$ from logits, we generate a second set of pseudo-labels from the representation space. 
The logit space is task-specific and retains only information directly useful for assigning pixel classes, whereas the representation space preserves richer semantics for distance-based matching, making their combination a more robust source of pseudo-label supervision.
Unlike the prevailing single-prototype assumption \cite{yuan2024effective,nassar2023protocon}, which struggles with the rich intra-class variability of medical images, our method uses multiple prototypes per class to create a fine-grained representation. Then pseudo-labels $y^{u, \text{rep}}$ are generated by assigning each pixel the class of its most similar prototype.

To generate $K$ prototypes for each class, we first partition the unlabeled pixels belonging to that class into $K$ disjoint subsets using a series of confidence thresholds. At each iteration, the $k$\textsuperscript{th} prototype $\rho^c_k$ is then calculated as the centroid of the representation subset: $\rho^c_k = \frac{1}{N^c_k}  \sum_{i}^{N^c_k} \bm{z}_i^c$, where $N^c_k$ is the total number of representations in the $k$\textsuperscript{th} subset.
To ensure these prototypes are temporally stable, we update them using an Exponential Moving Average (EMA):
\begin{equation}
\rho^c_k(t) = \alpha \rho^c_k(t-1) + (1 - \alpha)\rho^c_k,
\label{eq:prototype}
\end{equation}
where $\rho^c_k(t)$ and $\rho^c_k(t-1)$ denote the prototypes at iteration $t$ and $t-1$, respectively. $\rho^c_k$ is the newly computed centroid at step $t$ and $\alpha$ controls the update speed.




For an unlabeled pixel, we score each class by the maximum cosine similarity between its feature $\bm{z}^c_i$ and that class's prototypes. We apply a softmax with temperature $T_1$ across the class scores to obtain $p_i^{u,\text{rep}}$ and assign the class with the highest probability as the representation pseudo-label $y_i^{u, \text{rep}}$:

\begin{gather}
\scalebox{0.9}{$\displaystyle
p_i^{u,\text{rep}}
= \operatorname{softmax}\!\left(
\left(
\max_{1 \le k \le K}
\frac{\operatorname{sim}(\bm{z}^c_i, \rho_k^c(t))}{T_1}
\right)_{c \in \mathcal{C}}
\right)
$}
\label{eq:pseudo_sim}\\
\scalebox{0.9}{$\displaystyle
y_i^{u,\text{rep}}
= \arg\max_{c \in \mathcal{C}} p_{i,c}^{u,\text{rep}}
$}
\label{eq:pseudo_rep}
\end{gather}

\subsection{Dual-space Fine-grained Selection}
\label{subsec:method-dual-space-sel}



To identify valuable unlabeled pixels (Discussion in Sec.~\ref{subsec:method-prelim}), we introduce \textbf{DFS} (dual-space fine-grained selection), which considering confidence and long-term cross-space consistency, thereby maximizing the utilization of unlabeled pixels.

DFS adapts three-way partitioning scheme \cite{swayamdipta2020dataset,cheng2025cgmatch} and EMA-based thresholding \cite{chen2023softmatch} to pixel-level selection. It first identifies \textbf{easy-to-learn pixels} as those with high logit confidence. The easy set at iteration $t$, $\mathcal{U}_e^t \subseteq D_u$, is defined as:
\begin{equation}
\mathcal{U}_e^t = \left\{ (u_i, y_i^{u,\text{lgt},t}) \,\middle|\, \max(p_i^{u,\text{lgt},t}) \geq \tau_e^t \right\},
\label{U_e}
\end{equation}
where $\tau_e^t$ is a dynamic confidence threshold at iteration $t$.

However, confidence alone is insufficient: pixels with low instantaneous confidence are typically discarded, yet a subset of them can still provide reliable learning signals.
Intuitively, pixels whose logit and representation predictions remain consistent over time tend to reflect stable structural semantics, even if their instantaneous confidence is low.
To quantify this temporal cross-space consistency, we introduce \textbf{Consistency Count (CC)}. 
For each unlabeled pixel $u_i$ at iteration $k$, we record whether its logit prediction $y_i^{u,\text{lgt},k}$ agrees with its representation prediction $y_i^{u,\text{rep},k}$.
We then define the CC score as the average agreement over a history of $t$ iterations:
\begin{equation}
\text{CC}_i^t = \frac{1}{t} \sum_{k=1}^{t} \mathbb{I}\!\left( y_i^{u,\text{lgt},k} = y_i^{u,\text{rep},k} \right)
\label{eq:cc}
\end{equation}
where $\mathbb{I}(\cdot)$ denotes the indicator function.

Using CC jointly with standard confidence, we define the \textbf{ambiguous pixels} set $\mathcal{U}_a^t$ as pixels with low confidence but high temporal cross-space consistency:
{\small
\begin{equation}
\mathcal{U}_a^t = \left\{ (u_i, y_i^{u,\text{fus},t}) \,\middle|\, 
\max\!\big(p_i^{u,\text{lgt},t}\big) < \tau_e^t \;\wedge\; \text{CC}_i^t \geq \tau_a^t \right\},
\label{U_a}
\end{equation}
}%
where $\tau_a^t$ is a dynamic consistency threshold at iteration $t$, and $y_i^{u,\text{fus},t}$ is defined in Sec.~\ref{subsec:method-refining-pseudo-labels}.

\vspace{-5pt}
\paragraph{Dynamic thresholding.}
To ensure stable and reliable sample selection, the $\tau_e^t$ and $\tau_a^t$ in Eq.~\ref{U_e} and Eq.~\ref{U_a} are dynamically adjusted at each iteration $t$ using an EMA to adapt to the model's current learning state. Specifically, we set
\begin{equation}
\tau_*^t = m \cdot \tau_*^{t-1} + (1 - m) \cdot \mu_*^t,
\label{eq:t}
\end{equation}
where $*$ denotes either $e$ (for easy) or $a$ (for ambiguous), $m$ is a momentum coefficient, and $\mu_*^t$ is the mean statistic for the current unlabeled batch, given by $\mu_e^t = \frac{1}{B_u} \sum_{i=1}^{B_u} \max(p_i^{u,\text{lgt},t})$ and $\mu_a^t = \frac{1}{B_u} \sum_{i=1}^{B_u} \text{CC}_i^t$.

%

\subsection{Dual-space Adaptive Refinement}
\label{subsec:method-refining-pseudo-labels}

Our \textbf{DARE} (Dual-space Adaptive Refinement) strategy addresses the second challenge: leveraging low confidence pixels. Instead of discarding them like prior methods, DARE generates a new, more reliable soft pseudo-labels $p_i^{\text{fus}}$ by adaptively fusing structural and semantic cues from the representation and logit spaces.
This fusion is weighted by the reliability of each space's prediction. We define a reliability score for each space, $\text{score}_{i}^{\text{*}}$, based on two components: its instantaneous and temporal prediction confidence $\text{TC}_i^{t,\text{*}}$: $\text{score}_{i}^{\text{*}} = \max\!\big(p_i^{u,\text{*},t}\big) \,+\, \text{TC}_i^{t,\text{*}},$
where $*$ denotes either the logit (\textit{lgt}) or representation (\textit{rep}) space. The specific computation of $\text{TC}$ is described in implementation details.

To adaptively balance the contributions of each space, these scores are then used to  compute a normalized weight $\alpha_i = \text{score}_{i}^{\text{lgt}} / (\text{score}_{i}^{\text{lgt}} + \text{score}_{i}^{\text{rep}})$.
The final fused soft pseudo-label is the weighted average:
\begin{equation}
p_i^{u,\text{fus},t} = \alpha_i \cdot p_i^{u,\text{lgt},t} + (1 - \alpha_i) \cdot p_i^{u,\text{rep},t}.
\end{equation}
We then obtain the fused hard pseudo-label $y_i^{u,\text{fus},t}= \arg\max\limits_{c\in \mathcal{C}} ( p_i^{u,\text{fus},t})$, as used in Eq.~\ref{U_a}. This adaptive fusion allows the model to dynamically assign stronger weight to the space with higher semantic reliability.
It thus mitigates potential pseudo-label noise and allows ambiguous pixels that would otherwise be discarded to be safely used for training, improving the utilization of unlabeled data.


%

\subsection{Learning from the Selected Samples}
\label{subsec:method-learn-from-sel}

Refined pseudo-labels $Y^{u,\text{rfe}}_A$ and $Y^{u,\text{rfe}}_B$ are constructed for each model using the easy and refined ambiguous pixel sets ($\mathcal{U}_e^t \cup \mathcal{U}_a^t$) from our DFS strategy. These high-quality labels provide robust supervision for both the logit and representation space predictions of the peer student model, enforcing a strong dual-space consistency.

The total loss for each student model (e.g., model $A$) combines the standard supervised loss, unsupervised CPS loss and contrastive loss:
\begin{equation}
\mathcal{L}_{A} = \mathcal{L}_{\text{sup}(A)} + 
w_{\text{cps}} \mathcal{L}_{\text{cps}(A)} + 
w_{\text{cl}} \mathcal{L}_{\text{cl}(A)},
\end{equation}
where $w_{cps}$ follows a Gaussian warm-up function \cite{luo2022}: $w_{cps}(i) = 0.1\cdot \exp( -5(1-i/t_\mathrm{total})^2 )$,  where $i$ is the index of the current iteration and $t_\mathrm{total}$ is the total number of iterations, while $w_{cl}$ is set to a constant value of $10^{-3}$.

We extend the CPS objective to supervise both logit and representation predictions simultaneously. This encourages cross-model consistency in both semantic and structural features. The loss for model $A$ is constructed as:
{\small
\begin{equation}
\mathcal{L}_{\text{cps}(A)} = \mathcal{L}_{\text{dice}}\left(P^{u,\text{lgt}}_A, Y^{u,\text{rfe}}_B\right) + 
\mathcal{L}_{\text{dice}}\left(P^{u,\text{rep}}_A, Y^{u,\text{rfe}}_B\right).
\end{equation}
}%
To encourage more discriminative pixel-level representations, we adopt a prototype-based contrastive loss $\mathcal{L}_{\text{cl}}$. 
This pulls each pixel representation $z^c_i$ toward its corresponding class prototype $\{\rho^c_k\}_{k=1}^K$, while pushing it away from those of other classes $z^{\tilde{c}}_i$. The loss is supervised by $Y^l$ and $Y^{u,\text{rfe}}$:
%
\begin{equation}
\label{eq:proto-cl}
\resizebox{0.88\linewidth}{!}{$
\displaystyle
\mathcal{L}_{\text{cl}}
=
-\frac{1}{|\mathcal{C}|}
\sum_{c \in \mathcal{C}}
\frac{1}{|\mathcal{Z}^c|}
\sum_{z^c_i \in \mathcal{Z}^c}
\log
\frac{
\frac{1}{K} \sum_{k=1}^{K}
e^{\operatorname{sim}(z^c_i, \rho^c_k)/T_2}
}{
\frac{1}{K} \sum_{k=1}^{K}
e^{\operatorname{sim}(z^c_i, \rho^c_k)/T_2}
+ N
}
$}
\end{equation}
\begin{equation*}
N =
\sum_{(z^{\tilde{c}}_i, \tilde{c}) \in \mathcal{Z}^{\mathcal{C} \setminus c}}
e^{\operatorname{sim}(z^c_i, z^{\tilde{c}}_i)/T_2}.
\end{equation*}
Here $\mathcal{Z}^c$ is the set of such features, $\mathcal{Z}^{\tilde{c}}$ is the set of features belonging to class $\tilde{c} \neq c$, $K$ is the number of prototypes, $T_2$ is the temperature, and $\operatorname{sim}(\cdot,\cdot)$ denotes cosine similarity.
%

\section{Experiments}
\subsection{Experimental Setup}
\label{sec:set_up}
\begin{table}[t]
  \centering
  \renewcommand*{\arraystretch}{0.8}
    \centering
    \setlength{\tabcolsep}{1pt}
    \scalebox{0.75}
    {
    \begin{tabular}{@{}llcccccccc@{}}
    \toprule
    \multirow{2}{*}{\textbf{Labeled \hspace{2pt}}} & \multirow{2}{*}{\textbf{Methods}} & \multicolumn{2}{c}{\textbf{Mean}}  & \multicolumn{2}{c}{\textbf{Myo }}  & \multicolumn{2}{c}{\textbf{LV }} & \multicolumn{2}{c}{\textbf{RV }}
    \\\cmidrule(lr){3-4}\cmidrule(lr){5-6}\cmidrule(lr){7-8}\cmidrule(l){9-10}
    & & DSC$\uparrow$& HD$\downarrow$ & DSC$\uparrow$ & HD$\downarrow$ & DSC$\uparrow$ & HD$\downarrow$  & DSC$\uparrow$ & HD$\downarrow$ \\
    \midrule
    \multirow{2}{*}{\makecell{70\\(100\%)}}
    & UNet-FS & 91.7  & 4.0  & 89.0  & 5.0 & 94.6  & 5.9  & 91.4 & 1.2  \\
    & BATFormer & 92.8  & 8.0    &90.3  & 6.8 & 96.3 & 5.9&  92.0  & 11.3  \\
     \midrule
     \multirow{10}{*}{\makecell{7\\(10\%)}}
     & UNet-LS  & 75.9   & 10.8 & 78.2  &8.6 & 85.5  &13.0& 63.9 &10.7  \\
      
    &UAMT & 81.1  & 11.2 &  80.1& 13.7& 87.1 & 18.1 & 77.6   & 14.7\\
    &ICT & 82.4 & 7.2 & 81.5  & 7.8  & 87.6 & 10.6 & 78.2 & 3.2\\
    &CCT & 84.0 & 6.6 & 82.3  & 5.4 & 88.6& 
9.4 & 81.0 & 5.1 \\
    &CPS & 85.0& 6.6& 82.9   &6.6 & 88.0 &10.8 & 84.2 & 2.3\\
    &CTS & 86.4 & 8.6 & 84.4 & 6.9  & 90.1 & 11.2 & 84.8 & 7.8\\
     & MCSC & 89.4 &  \underline{2.3} &  \underline{87.6} & \textbf{1.1}   & \bf{93.6} &  3.5 &  87.1 &  \underline{2.1}\\
     & SaEn  & 87.7 & 6.9  & 85.7 & 6.4  & 90.2 & 10.4 & 87.0 & 3.8 \\
    & AD-MT & 88.9 & 3.8 & 86.7 & 2.8 & 92.5 & 2.7 & 87.6 & 5.9 \\
    & CCT-R & \underline{90.3} & \bf{1.6} & 87.4 & 1.4 & 92.7 & \bf{2.2} &\bf{90.9} & \bf{1.3} \\
    & Ours & ${\bf 90.7 \pm {\scriptstyle 0.2}}$ & ${\bf 1.6 \pm {\scriptstyle 0.6}}$ & \bf{87.8 }& \underline{1.3} & \underline{93.4} & \underline{2.3} &\underline{90.8} & \bf{1.3} \\
     \midrule
     \multirow{10}{*}{\makecell{3\\(5\%)}}
     & UNet-LS  & 51.2   & 31.2 & 54.8  & 24.4 & 61.8  &24.3& 37.0 & 44.4  \\
    &UAMT & 61.0  & 25.8 & 61.5   & 19.3&  70.7& 22.6& 50.8 & 35.4\\
    &ICT & 58.1 & 22.8 & 62.0  & 20.4  & 67.3 & 24.1 & 44.8 & 23.8\\
    &CCT & 58.6 & 27.9 & 64.7  & 22.4& 70.4& 27.1 & 40.8 &34.2 \\
    &CPS & 60.3& 25.5& 65.2   &18.3 & 	72.0 &22.2 & 43.8 & 35.8 \\
    &CTS & 65.6 & 16.2 & 62.8 &11.5  & 76.3 & 15.7 & 57.7 & 21.4\\
    & MCSC & 73.6 & 10.5  & 70.0 & 8.8 & 79.2& 14.9& 71.7 & 7.8\\
    & SaEn & 79.9 & 8.9  & 77.9 & 7.9  & 87.9 & 7.9  & 73.8 & 10.8 \\
    & CCT-R & 85.7 & \underline{2.0} & 83.8 & \underline{1.4} & 89.9 & \bf{2.4} & \underline{83.5} & \underline{2.1} \\
    & AD-MT & \underline{87.6} & 3.9 & \bf{87.0} & 1.9 & \underline{92.2} & 3.2 & \underline{83.5} & 6.4 \\
     & Ours & ${\bf 88.8 \pm {\scriptstyle 0.3}}$& ${\bf 1.8 \pm {\scriptstyle 0.3}}$& \underline{85.8} & \bf{1.2 }&\bf{ 92.6 }&\underline{ 2.5 }& \bf{87.8 }& \bf{1.6} \\

    \midrule
    \multirow{6}{*}{\makecell{1\\(1.4\%)}}
    & UNet-LS  &  26.4   & 60.1 & 26.3  & 51.2 & 28.3  & 52.0& 24.6 & 77.0  \\

    &CTS & 46.8 &  36.3  & 55.1 & 5.5&	64.8 & \underline{4.1} &20.5 & 99.4\\
     &MCSC & 58.6  & 31.2& 64.2 &13.3&	78.1 &  12.2 & 33.5 & 68.1\\
     & SaEn  & 75.9 & 10.5 & 72.1 & 6.7  & 85.7 & 9.6  & 69.9 & 15.3 \\
       & CCT-R & 80.4 & \underline{3.5} & 78.3 & \underline{3.2} & 83.6 &  {4.3} & \underline{79.3} & \bf{2.9} \\
       & AD-MT & \underline{83.3} & 5.5 & \bf{82.8} & \underline{3.2} & \underline{90.4} & 7.1 & 76.7 & 6.1 \\
       & Ours &${\bf 85.1 \pm {\scriptstyle 0.3}}$&${\bf 2.7 \pm {\scriptstyle 0.3}}$ & \underline{81.9}& \bf{1.5} & \bf{91.2} &  \bf{2.9} & \bf{82.2} &\underline{3.6} \\
    \bottomrule 
    \end{tabular}
    }
    \caption{Segmentation results on ACDC for our method and baselines. Bold: best results, underline: second-best results.}
    \label{tab:acdc}
\end{table}

\paragraph{Datasets and Metrics.}

We evaluate our framework on three benchmarks: \textbf{ACDC}~\cite{bernard2018deep} contains 100 cardiac MRI cases with three structures. \textbf{Synapse}~\cite{landman2015miccai} contains 30 abdominal CT cases with eight organs. \textbf{BraTS2019}~\cite{bakas2017advancing} contains 335 multi-modal brain MRI cases. We assess 2D segmentation performance using the Dice coefficient (DSC) and 95$\%$ Hausdorff Distance (HD). The benchmark details are provided in Appendix A.1.

\paragraph{Implementation details.}
All models are trained for 40K iterations with AdamW. Each batch consists of 12 labeled and 12 unlabeled images. We report means and standard deviations over five runs using different random seeds. Further details and baselines are provided in Appendix~A.2 and A.4.

\subsection{Comparison with Existing Methods}

\begin{table}[t]
	\renewcommand*{\arraystretch}{0.9}
	\centering
        \setlength{\tabcolsep}{1pt}
	\resizebox{\linewidth}{!}{
		\begin{tabular}{@{}c c c c c c c c c c c c@{}}
			\toprule
			\textbf{Labeled \hspace{2pt}} & \textbf{Methods} & DSC$\uparrow$ & HD$\downarrow$ & \textbf{Aorta} & \textbf{Gallb} & \textbf{Kid$\_$L} & \textbf{Kid$\_$R} & \textbf{Liver} & \textbf{Pancr} & \textbf{Spleen} & \textbf{Stom} \\
			\midrule
            \multirow{2}{*}{\makecell{18\\(100\%)}}
            &  UNet-FS  & 75.6 & 42.3 & 88.8 & 56.1 & 78.9 & 72.6 & 91.9 & 55.8 & 85.8 & 74.7 \\
			&  nnFormer & 86.6 & 10.6 & 92.0 & 70.2 & 86.6 & 86.3 & 96.8 & 83.4 & 90.5 & 86.8 \\
			\midrule
            \multirow{9}{*}{\makecell{4\\(20\%)}}
			& UNet-LS & 47.2 & 122.3 & 67.6 & 29.7 & 47.2 & 50.7 & 79.1 & 25.2 & 56.8 & 21.5 \\
			& UAMT & 51.9 & 69.3 & 75.3 & 33.4 & 55.3 & 40.8 & 82.6 & 27.5 & 55.9 & 44.7 \\
			& ICT & 57.5 & 79.3 & 74.2 & 36.6 & 58.3 & 51.7 & 86.7 & 34.7 & 66.2 & 51.6 \\
			& CPS & 57.9 & 62.6 & 75.6 & 41.4 & 60.1 & 53.0 & 88.2 & 26.2 & 69.6 & 48.9 \\
			&CTS & 64.0 &  56.4 & {79.9} & 38.9 & 66.3 & 63.5 & 86.1 & 41.9 & 75.3 &60.4 \\
            & SaEn & 65.5 & 31.2 & \underline{80.4} & 43.3 & 74.9 & 72.2 & 92.3 & 30.9 & 79.5 & 50.5 \\
                & MCSC & 68.5 & 24.8 & 76.3 & \underline{44.4} & {73.4} &  {72.3} & 91.8 &46.9 & 79.9 & 62.9 \\
                & AD-MT  & 69.4 & 45.9 & 80.3 & 31.1 & \bf{84.0} & \bf{81.3} & 92.1 & 39.4 & 85.0 & 61.7  \\
		    & CCT-R  & \underline{71.4} & \underline{21.1} & \underline{80.4} & 42.3 & {73.0} & 70.0 & \bf{93.7} & \underline{49.4} & \bf{87.9} & \bf{74.2} \\
            & Ours  & ${\bf 73.2 \pm {\scriptstyle 0.2}}$ & ${\bf 19.2 \pm {\scriptstyle 1.1}}$ & \bf{80.5} & \bf{49.1} & \underline{75.3} & \underline{74.8} & \underline{93.5} & \bf{52.3} & \underline{86.8} & \underline{73.6} \\
			\midrule
            \multirow{9}{*}{\makecell{2\\(10\%)}}
			& UNet-LS & 45.2 & 55.6 & 66.4 & 27.2 & 46.0 & 48.0 & 82.6 & 18.2 & 39.9 & 33.4 \\
			& UAMT & 49.5 & 62.6 & 71.3 & 21.1 & 62.6 & 51.4 & 79.3 & 22.8 & 58.2 & 29.0 \\
			& ICT  & 49.0 & 59.9 & 68.9 & 19.9 & 52.5 & 52.2 & 83.7 & 25.4 & 53.2 & 36.0 \\
			& CPS  & 48.8 & 65.6 & 70.9 & 21.3 & 58.0 & 45.1 & 80.7 & 23.5 & 58.0 & 32.7 \\
            & SaEn & 52.6 & 32.8 & 72.8 & 17.3 & 62.0 & 67.0 & 87.8 & 18.5 & 66.4 & 29.1 \\
			& CTS  & 55.2 & 45.4 & 71.5 & 25.6 & 62.6 & 67.5 & 78.2 & 26.3 & 75.9 & 34.3 \\
                & MCSC &  61.1 &  32.6 & 73.9 & 26.4 &  69.9 & 72.7 & 90.0 & 33.2 & 79.4 & 43.0  \\
                & AD-MT  & 66.2 & 47.7 & 79.2 & 33.9 & \bf{83.3} &  \bf{79.1} & 89.7 & 30.6 & \bf{86.6}& 47.2 \\
			& CCT-R & \underline{66.5} & \bf{19.7} & \underline{77.6} & \underline{34.4} & {75.1} & 74.2 & \bf{92.6} & \bf{39.5} & {82.1} & \bf{56.1} \\
            & Ours & ${\bf 66.7 \pm {\scriptstyle 0.1}}$ & \underline{$27.1 \pm {\scriptstyle 1.4}$} & \bf{79.7} & \bf{38.0} & \underline{76.2} & \underline{75.5} & \underline{91.4} & \underline{36.1} & \underline{86.5} & \underline{50.5} \\
			\bottomrule
		\end{tabular}
	}
    \caption{Comparison of segmentation results on Synapse.}
    \label{tab:synapse}
\end{table}

\begin{figure}[t]
\centering
\includegraphics[width=1\linewidth]{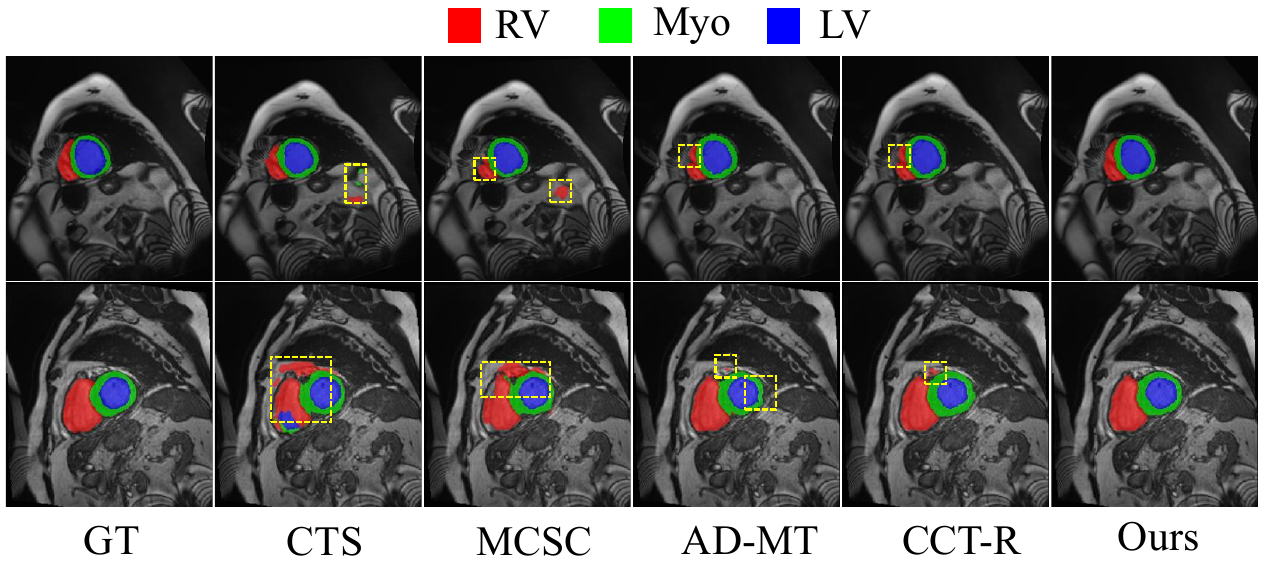}
\vspace{-15pt}
\caption{Qualitative results on ACDC with 3 labeled cases.}
\label{fig:acdc-qualitative}
\end{figure}

\paragraph{ACDC.}
Table~\ref{tab:acdc} compares CollaSpace with the baselines using 7, 3, and 1 labeled cases. With 7 labeled cases (10$\%$), CollaSpace outperforms CTS (DSC of 90.7$\%$ vs.~86.4$\%$, HD of 1.6 mm vs.~8.6 mm). It also surpasses CCT-R (DSC: 90.3$\%$, HD: 1.6 mm), and reaches a performance level comparable to the fully supervised UNet-FS (DSC: 91.7$\%$). 
With 3 labeled cases (5$\%$), ours surpasses CTS by 23.2$\%$ and AD-MT by 1.2$\%$ in DSC, and significantly reduces HD to 1.8 mm. When supervision is reduced to only 1 labeled case (1.4$\%$), CollaSpace still outperforms CTS by 38.3$\%$ and AD-MT by 1.8$\%$ in DSC. Its HD is 2.7mm, vs.~36.3 mm for CTS and 5.5mm for AD-MT, confirming its effectiveness in extremely low-supervision scenarios. 
Figure~\ref{fig:acdc-qualitative} (top two rows) shows baselines suffer from over- or mis-segmentation of RV, while Myo has boundary inconsistencies and LV is also mis-segmented in places by CTS and AD-MT. In contrast, our method consistently segments all structures accurately. 

\begin{figure}[t]
\centering
\includegraphics[height=3.2cm,keepaspectratio]{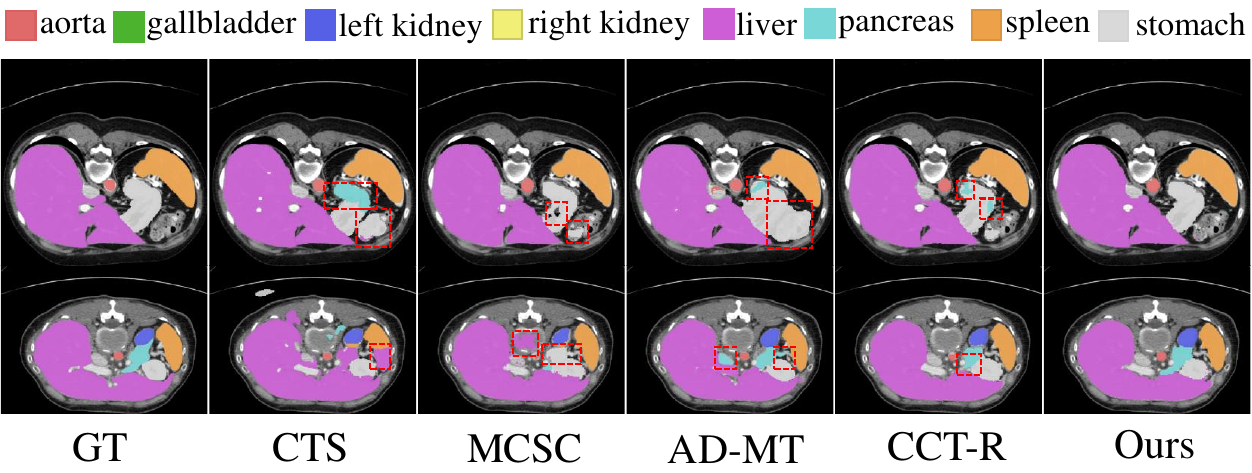}
\vspace{-18pt}
\caption{Qualitative results on Synapse (2 labeled cases).}
\label{fig:synapse-qualitative}
\end{figure}

\begin{table}[t]
  \centering
  \renewcommand*{\arraystretch}{0.95}
    \centering
    \setlength{\tabcolsep}{1pt}
    \resizebox{\linewidth}{!}{
    {
    \begin{tabular}{@{}llcccccccc@{}}
    \toprule
    \multirow{2}{*}{\textbf{Labeled \hspace{2pt}}} & \multirow{2}{*}{\textbf{Methods}} & \multicolumn{2}{c}{\textbf{Mean}}  & \multicolumn{2}{c}{\textbf{WT}}  & \multicolumn{2}{c}{\textbf{TC}} & \multicolumn{2}{c}{\textbf{ET}}
    \\\cmidrule(lr){3-4}\cmidrule(lr){5-6}\cmidrule(lr){7-8}\cmidrule(l){9-10}
    & & DSC$\uparrow$& HD$\downarrow$ & DSC$\uparrow$ & HD$\downarrow$ & DSC$\uparrow$ & HD$\downarrow$  & DSC$\uparrow$ & HD$\downarrow$ \\
    \midrule
    \multirow{2}{*}{\makecell{267\\(100\%)}}
    & UNet-FS & 78.4  & 6.6  & 87.1  & 6.3 & 80.6  & 8.6  & 67.5 & 4.7  \\
    & TransBTS & 82.9  &7.0    &88.9  & 7.6 & 81.4 & 7.6&  78.4  & 5.9  \\
     \midrule
     \multirow{5}{*}{\makecell{27\\(10\%)}}
      & SaEn & 63.4 & 14.0 & 68.1 & 15.2 & 62.7 & 19.8 & 59.3 & 7.0 \\
     & UNet-LS  &70.1   & 8.9 & 80.5  &9.6 & 69.2  &\underline{10.8}& 60.6 & 6.4  \\
     & AD-MT & 70.6 & 10.5 & 76.8 & 10.7 & \bf{73.0} & 12.4 & 62.2 & 8.5 \\
    &CPS & 72.1& \underline{8.7}& 83.1   &\bf{9.0} & 70.2 &11.3 & 63.3 & \underline{5.9}\\
    &CTS & 74.1 & 10.1 & 84.8 & 11.3  & 72.4 & 12.5 & \underline{65.2} & 6.5\\
     & MCSC & \underline{74.5} &  10.6 &  \underline{85.9} & 14.0   & 72.3 &  11.6 &  65.1 & 6.3\\
    & Ours & ${\bf 75.4 \pm {\scriptstyle 0.2}}$ & ${\bf 8.3 \pm {\scriptstyle 0.5}}$ & \bf{87.0 }& \underline{9.2} & \underline{72.9} & \bf{10.3} &\bf{66.3} & \bf{5.4} \\
     \midrule
     \multirow{5}{*}{\makecell{13\\(5\%)}}
     & SaEn & 61.1 & \underline{11.0} & 68.1 & \underline{10.9} & 59.9 & \underline{13.8} & 55.4 & 8.2 \\
     & UNet-LS  & 62.9   & 23.5 & 74.7  & 24.2 & 57.2  & 28.3 & 56.7 & 17.9 \\
    &CPS & 67.6& 15.1& 79.7   &17.7 & 	63.4 &19.0 & 59.8 & 8.6 \\
    &CTS & 68.8 & 20.8 & 79.7 &22.4  & 64.1 & 27.9 & 62.6 & 12.1\\
    & AD-MT & 69.3 & 12.0 & 77.6 & 15.3 & 67.7 & 13.9 & 62.7 & \underline{6.8} \\
    & MCSC &\underline{71.8} & 15.9  & \underline{82.6} & 25.2 & \underline{69.1}& 13.9 & \underline{63.6} & 8.7\\
    & Ours & ${\bf 73.9 \pm {\scriptstyle 0.3}}$& ${\bf 8.4 \pm {\scriptstyle 0.3}}$& \bf{86.0} & \bf{8.3 }&\bf{ 70.8 }&\bf{ 11.4 }& \bf{66.1 }& \bf{6.3} \\
    \bottomrule 
    \end{tabular}
    }}
    \caption{Comparison of segmentation results on BraTS2019.}
    \label{tab:brats19}
    \vspace{-10pt}
\end{table}

\begin{table}[t]
\centering
\resizebox{0.95\linewidth}{!}{
\begin{tabular}{@{}c c c c c c c c c c c@{}}
\toprule
\multirow{2}{*}{PCL} &
\multirow{2}{*}{MP} &
\multirow{2}{*}{RS} &
\multicolumn{3}{c}{DFS} &
\multirow{2}{*}{DARE} &
\multicolumn{2}{c}{\textbf{1 (1.4$\%$)}} &
\multicolumn{2}{c}{\textbf{3 (5$\%$)}} \\
\cmidrule(lr){4-6}\cmidrule(lr){8-9}\cmidrule(lr){10-11}
& & & EMA & CG & CC & &
DSC$\uparrow$ & HD$\downarrow$ &
DSC$\uparrow$ & HD$\downarrow$ \\
\midrule
       &        &        &        &        &        &        & 46.8 & 36.3 & 65.6 & 16.2 \\
\cmark &        &        &        &        &        &        & 74.0 & 3.8  & 85.0 & 2.6  \\
\cmark & \cmark &        &        &        &        &        & 74.5 & 4.9  & 86.2 & \bf{1.4}  \\
\cmark & \cmark & \cmark &        &        &        &        & 74.8 & 3.8  & 85.9 & 2.4  \\
\cmark & \cmark & \cmark & \cmark &        &        &        & 64.0 & 4.1  & 71.1 & 3.4  \\
\cmark & \cmark & \cmark &        & \cmark &        &        & 66.6 & 5.4  & 75.5 & 3.5  \\
\cmark & \cmark & \cmark &        &        & \cmark &        & 84.1 & 2.8  & 87.9 & 2.3  \\
\cmark & \cmark & \cmark &        &        & \cmark & \cmark & \bf{85.1} & \bf{2.7}  & \bf{88.8} & 1.8  \\
\bottomrule
\end{tabular}}
\caption{Ablation study for the primary components of CollaSpace.
PCL: prototype contrastive loss; MP: multiple prototypes; RS: representation supervision; DFS: dual-space fine-grained selection; DARE: dual-space adaptive refinement.
All DFS variants share the global threshold (GT) update rule; without DARE, they use cross-space agreeing predictions for ambiguous pixels and ignore disagreements.}
\label{tab:ablation:components}
\end{table}

\begin{figure}[t]
\centering
\includegraphics[width=0.9\linewidth]{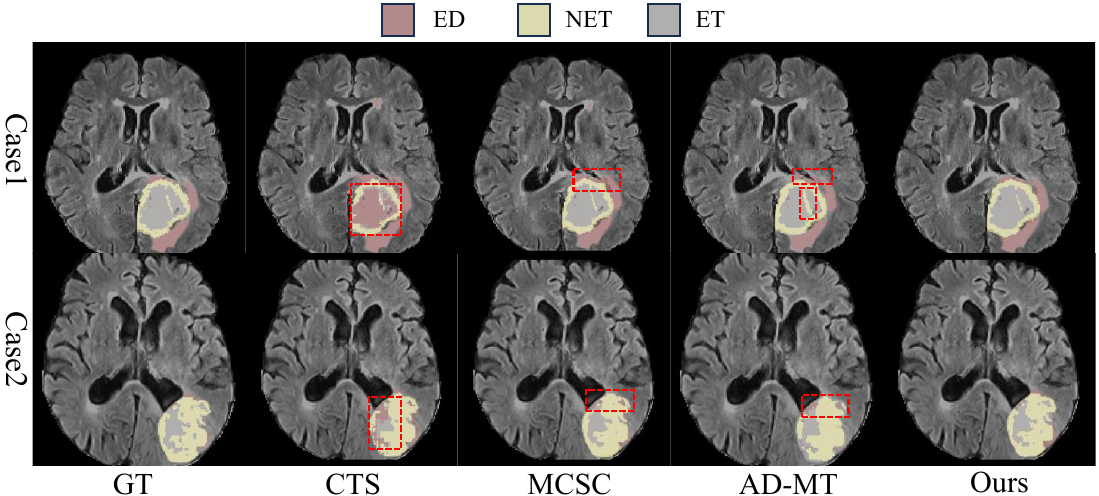}
\vspace{-6pt}
\caption{Qualitative results on BraTS2019 (13 labeled cases).}
\label{fig:brats-qualitative}
\vspace{-10pt}
\end{figure}

\paragraph{Synapse.}
On the more challenging Synapse dataset, CollaSpace achieves significant gains and is competitive with the fully supervised upper bound (UNet-FS: DSC 75.6$\%$), see Table~\ref{tab:synapse}. With 4 labeled cases (20$\%$), our method achieves 73.2$\%$ mean DSC and 19.2 mm, surpassing CTS (+9.2$\%$, --37.2 mm) and CCT-R (+1.8$\%$, --1.9 mm). With 10$\%$ labels, it continues to outperform CCT-R (66.7$\%$ vs.~66.5$\%$ DSC) and significantly outperforms CTS with 11.5$\%$ improvement in DSC and 18.3 mm HD reduction.
Qualitative results in Figure~\ref{fig:synapse-qualitative} (middle two rows) 
show that baselines misclassify the background as stomach (top case) and over-segment the stomach and liver (bottom case); smaller structures like the pancreas and spleen are often over-segmented or missed. By contrast, our method accurately segments every organ.

\paragraph{BraTS2019.}
On the multi-modal BraTS2019 dataset, CollaSpace also achieves significant gains and is competitive with the fully supervised upper bound (UNet-FS: DSC 78.4\%), as shown in Table~\ref{tab:brats19}. With 27 labeled cases (10\%), our method achieves 75.4\% mean DSC and 8.3 mm HD, outperforming CTS (+1.3\% DSC, --1.8 mm HD). The improvement is even larger in the low-label setting of 13 cases (5\%), with 73.9\% mean DSC and 8.4 mm HD, significantly surpassing CTS (+5.1\% DSC, --12.4 mm HD) and AD-MT (+4.6\% DSC, --3.6 mm HD). Qualitative results in Figure~\ref{fig:brats-qualitative} (bottom two rows) show that our approach reduces false positives in NET regions, better distinguishes ED and NET in small details, and alleviates under-segmentation, demonstrating robust performance across different tumor substructures. 

\paragraph{Computational Cost.}
CollaSpace introduces modest overhead: training is close to SaEn and inference remains comparable, while memory is lower than CCT-R. Full efficiency analysis is in Appendix B.


\begin{table}[t]
\centering
\scalebox{0.8}
{
            \begin{tabular}{@{}l c c c c@{}}
                \toprule
                \multirow{2}{*}{\textbf{Threshold}} & \multicolumn{2}{c}{\textbf{~1 (1.4$\%$)}}   &\multicolumn{2}{c}{\textbf{~3 (5$\%$)}} \\
                \cmidrule(lr){2-3}\cmidrule(l){4-5}
                &  DSC $\uparrow$ & HD $\downarrow$  & DSC $\uparrow$ & HD $\downarrow$ \\   
                \midrule
                Fixed Thresholding (0.90) & 76.2 & 4.6 & 86.9 & 2.9 \\
                Fixed Thresholding (0.95) & 80.1 & 7.9 & 87.3 & 2.4 \\  
                Self-Adaptive Thresholding & 81.5 & 3.4 & 88.2 & \textbf{1.7} \\ 
                Global Thresholding &\textbf{ 85.1} & \textbf{ 2.7} & \textbf{88.8 }& 1.8 \\ 
                \bottomrule
            \end{tabular}
            }
\caption{ Comparison of different thresholding strategies in the DFS strategy on ACDC.}
\label{tab:abla:t}
\end{table}

\begin{figure}[t]
\begin{center}
\includegraphics[width=0.85\linewidth]{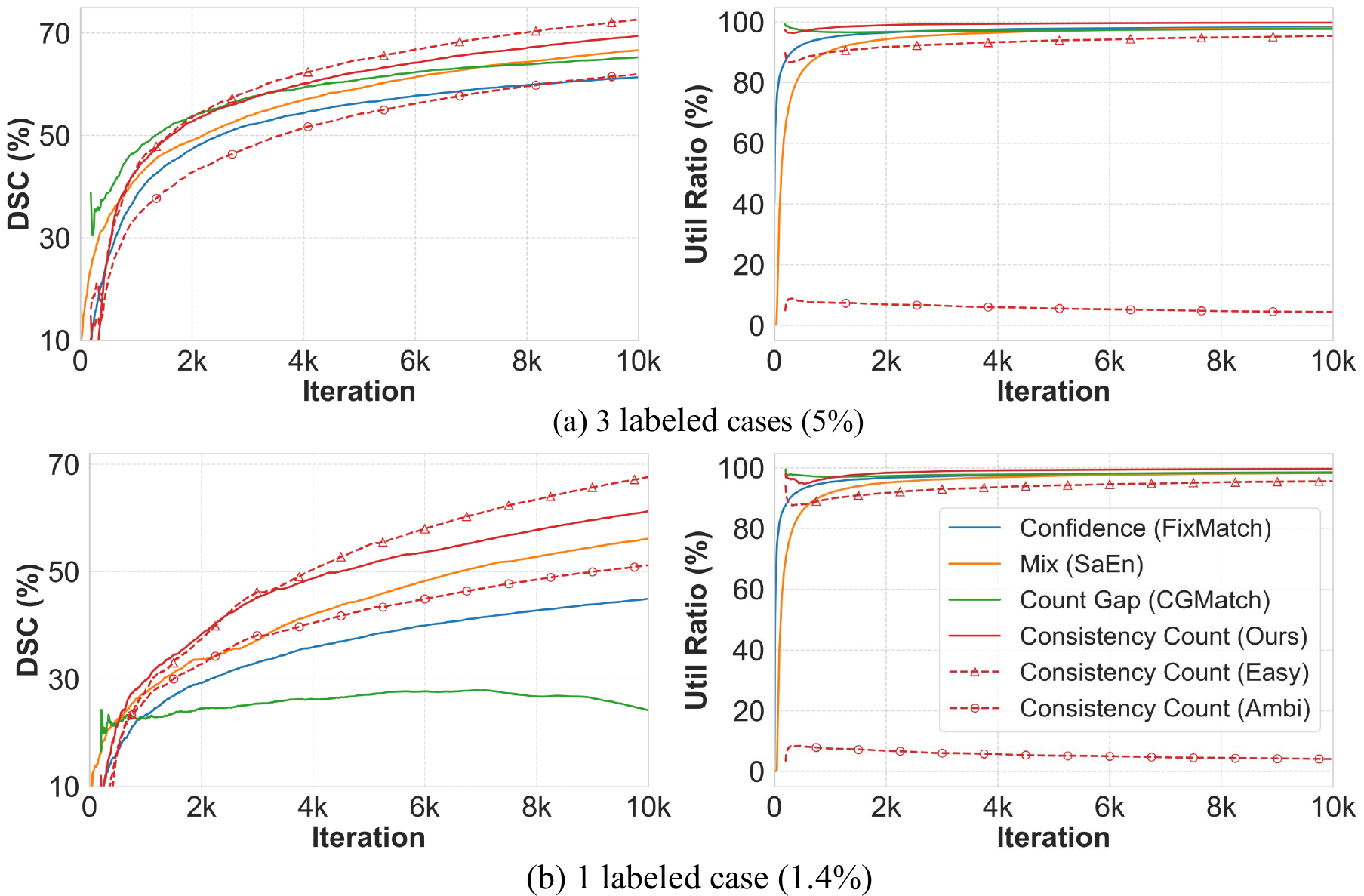}
    \end{center}
\caption{Comparison of pseudo-label quality (via Dice, left) and quantity (via utilization ratio, right) early in training.}
\label{fig:Quantity-quality}
\vspace{-10pt}
\end{figure}

\begin{table}[t]
\vspace{-5pt}
\centering
\setlength{\tabcolsep}{2pt}
\scalebox{0.8}
{
\begin{tabular}{@{}c c c c c c c c c@{}}
\toprule
\multirow{2}{*}{\textbf{Source}}& \multicolumn{4}{c}{\textbf{~1 (1.4$\%$)}} &\multicolumn{4}{c}{\textbf{~3 (5$\%$)}} \\
\cmidrule(lr){2-5}\cmidrule(lr){6-9}
& Mean& Myo& LV& RV& Mean& Myo  & LV & RV \\				
\midrule
Lgt  & 74.0 & 69.5 & 82.4 & 70.0 & 85.0 & 81.4 & 90.2 & 83.5 \\
Rep  & 55.0 & 50.5 & 63.6 & 50.9 & 84.6 & 82.6 & 89.9 & 81.3 \\ 
Mix (SaEn) & 74.8 & 68.5 & 84.8 & 71.1 & 85.9 & 82.0 & 90.3 & 85.3 \\  \midrule
Refine (Ours) & \bf{85.1} & \bf{81.6} & \bf{91.0} & \bf{82.7} & \bf{88.8} & \bf{85.7} & \bf{92.8} & \bf{87.8} \\ \bottomrule
\end{tabular} %
}
\caption{Accuracy on ACDC using different pseudo-labels.}
\label{labelmethod}
\end{table}

\subsection{Ablation Studies}

\subsubsection{Benefit of Components}

We conduct an ablation study on ACDC (Table~\ref{tab:ablation:components}). PCL substantially improves the CTS baseline, while MP and RS provide marginal overall gains. Building on PCL+MP+RS, DFS with CC improves DSC by 9.3/2.0 points for 1/3 labeled cases. Varying only DFS's selection statistic without DARE, CC outperforms EMA by 20.1/16.8 points and CG by 17.5/12.4 points; both alternatives underperform the no-DFS baseline, suggesting single-space temporal consistency can reinforce persistent errors (Figure~\ref{fig:Quantity-quality}(b), Table~S7). This comparison isolates CC's contribution within DFS. Finally, adding DARE further improves DSC by 1.0/0.9 points to 85.1\%/88.8\%. We also investigate the impact of key design choices, such as different baselines, network architecture and feature resolution Appendix~C.1--C.3.


\subsubsection{Dynamic Thresholding Strategies}
To determine the optimal thresholding strategy for our DFS, we compare three approaches: Fixed Thresholding, per-class Self-Adaptive Thresholding (SAT)~\cite{wang2022freematch}, and batch-wise Global Thresholding (GT)~\cite{chen2023softmatch}. As reported in Table~\ref{tab:abla:t}, the GT strategy consistently achieves the best performance. While a fixed threshold lacks adaptability and SAT can be unstable in low-label settings, the GT is more robust as it leverages the global prediction distribution throughout the whole training, providing a stable estimate.

\subsubsection{Effectiveness of Consistency Count}
Figure~\ref{fig:Quantity-quality} shows the superiority of CC over alternative criteria. While the dual-space SaEn also outperforms single-space approaches in DSC, its strict immediate consistency requirement leads to poor data utilization. In contrast, CC uses long-term consistency to maintain both high quality and near-100\% utilization. The refined ambiguous set boosts the DSC and utilization, especially with 1 labeled case.
In Figure~\ref{fig:data_map} 
we show data maps \cite{swayamdipta2020dataset}, tracking 100K randomly sampled unlabeled foreground pixels at iterations 2k, 10k and 40k. See Figure~\ref{fig:data_map} (a)–(c), these pixels evolve from a scattered distribution into three sets, demonstrating CC’s ability to separate pixels by learning difficulty. Figure~\ref{fig:data_map} (d) shows as training progresses, the easy set grows, the ambiguous set shrinks, and the hard set nearly disappears, with accuracy improving. We further analyze sensitivity to CC history-length, CC vs.\ generic temporal aggregation and failure cases in  Appendix~C.8, ~C.5 and~C.10.

\begin{figure}[htbp]
\begin{center}
\includegraphics[width=\linewidth]{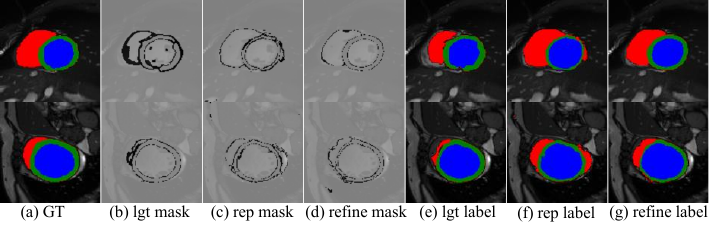}
\end{center}
\vspace{-10 pt}
\caption{Comparison of different pseudo-label sources.}
\label{fig:labelcompare}
\end{figure}
\vspace{-5pt}
\subsubsection{Effectiveness of Pseudo-label Refinement}
Table~\ref{labelmethod} shows DSC on ACDC when using pseudo-labels from the logit space, the representation space, SaEn, and our dual-space refinement. Ours significantly improves accuracy in all cases, with mean improvements of +10.3~\% and +2.9~\% with 1 and 3 labeled cases, compared to SaEn, which is based on instantaneous consistency. These results emphasize that our refinement strategy allows for adaptively using of the information available in both spaces.
%
Figure~\ref{fig:labelcompare} visualizes pseudo-labels from the logits, representations, and our dual-space refinement. The selection masks (b-d) show the logit and representation spaces discard different pixels, with the rep mask being more robust at organ boundaries. Our refined mask uses the most pixels from both, so the final refined pseudo-label (g) is visually closest to the ground truth (a), combining the advantages of both spaces.
We report pseudo-label quality with and without our modules in Appendix~C.4.

\begin{figure}[!t]
\begin{center}
\includegraphics[width=0.83\linewidth]{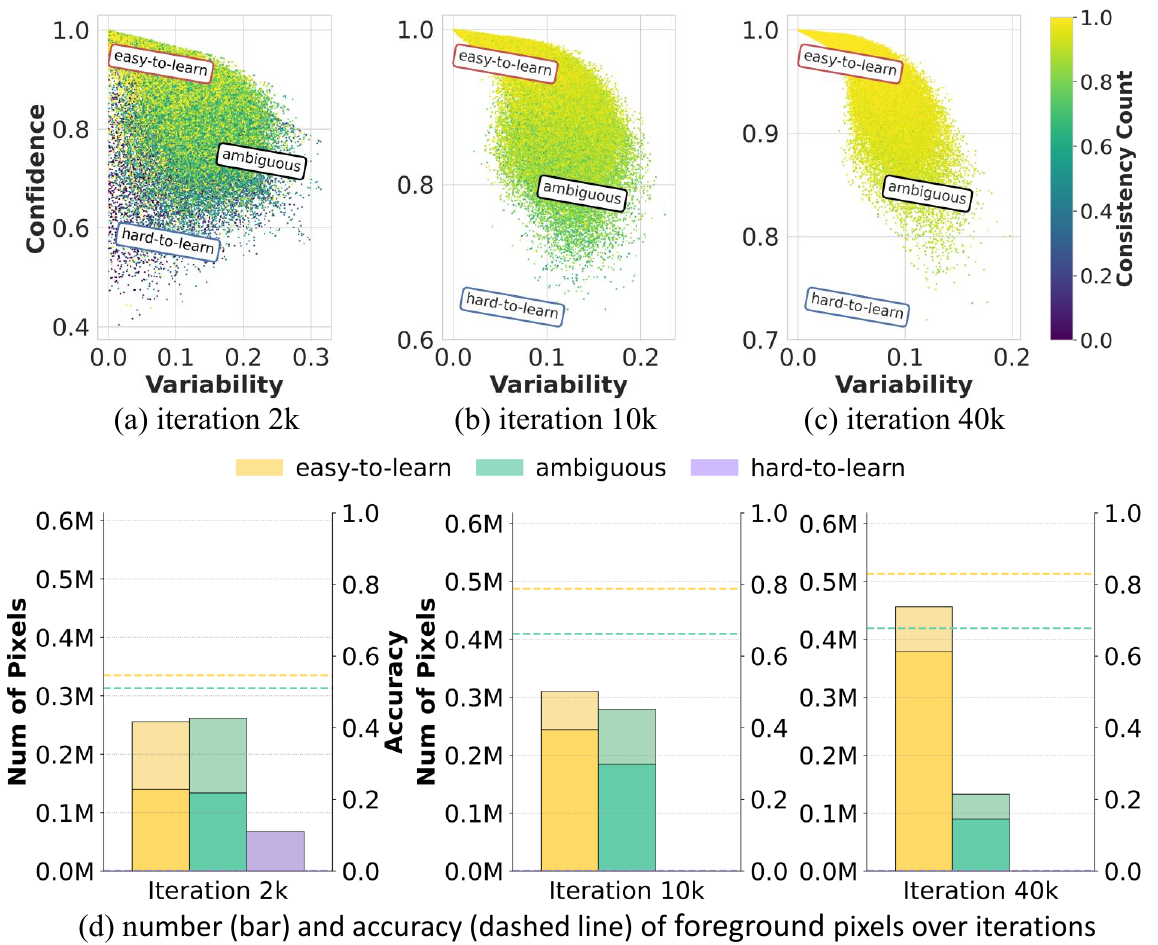}
\end{center}
\caption{Pixel distributions and set transformations of CollaSpace on ACDC with 3 labeled cases. (a)–(c) show pixel distributions across iterations, and (d) presents foreground counts, correct predictions, and accuracy.}
\label{fig:data_map}
\vspace{-10pt}
\end{figure}

\subsection{Application to Non-Medical Domains}
We further evaluate CollaSpace on three non-medical segmentation benchmarks, including Pascal~\cite{everingham2015pascal} for natural image segmentation and WHU-CD~\cite{ji2018fully}, LEVIR-CD~\cite{chen2020spatial} for remote sensing change detection. CollaSpace consistently outperforms previous SOTA methods, achieving 4.0\% and 1.2\% mIoU improvements under the {1/8} and {1/4} labeled settings on Pascal VOC, respectively. For remote sensing change detection, CollaSpace achieves superior performance under different supervision settings, outperforming UniMatch-V2 by 2.4\% mIoU on WHU-CD with 40\% labeled data and by 1.2\% mIoU on LEVIR-CD with 20\% labeled data (see Appendix~D).

\section{Conclusion}

We presented CollaSpace, a contrastive semi-supervised segmentation framework that facilitates knowledge exchange between logit and representation spaces. We introduced a long-term prediction consistency-based pixel selection strategy and ambiguous sample refinement to enhance pseudo-label quality. Extensive experiments validate the effectiveness of CollaSpace, achieving SOTA performance and strong generalization across medical, natural, and remote-sensing benchmarks under limited supervision.

\section*{Acknowledgments}

This work was supported by the National Natural Science Foundation of China (Grant No. 62576222) and the Department of Education of Guangdong Province (Grant No. 2023ZDZX2055). Additional support was provided in part by the China Scholarship Council (CSC).

\bibliography{aaai2027}




\section*{Supplementary material}

# CollaSpace: Consistency-Aware Space Collaboration for Contrastive Semi-Supervised Medical Image Segmentation
*Technical Appendix*


**Qianying Liu[*1,2], Zhuo He[*2], Nanqing Guo[3], Zhongfei Qing[4], Wanxuan Ru[5], Xiaojian Yuan[5], Yiran Guo[6], Yu Lu[†1,7], Paul Henderson[†2]**

[1]Shenzhen Technology University [2]University of Glasgow [3]Shenzhen University [4]Independent Researcher
[5]University of Science and Technology of China [6]Polytechnic Institute of Milan [7]University of Auckland


This provides Appendix material for our paper, "CollaSpace". We begin by detailing the experimental setup, including comprehensive descriptions of the datasets, metrics, implementation details, hyperparameter tuning and baselines. Following this, we present an analysis of the computational complexity (Table S1). We then include extensive ablation studies and analyses. We first investigate the impact of key design choices, such as network architecture (Table S3) and feature resolution (Table S4). We then demonstrate the general applicability of our modules on different baselines (Table S5). We also analyze the quality of our pseudo-labels (Figure S1), CC vs. generic temporal aggregation (Table S6) and the sensitivity to both the CC history length (Table S2) and the prototype generation method (Table S8). We provide a failure-case analysis (Figure S3) to reveal when long-term cross-space consistency may reinforce high-confidence errors and discuss potential directions for improvement. Finally, in Sec. D we show that our method can also be applied to natural-image and remote-sensing domains (Tables S9–S10), demonstrating its broader generalization capability beyond medical imaging.

## A Further Details on Experimental Setup

### A.1 Datasets and Metrics.

We measure the effectiveness of our proposed framework on three widely-used and challenging datasets for 2D medical image segmentation: **ACDC** (Bernard et al. 2018), **Synapse** (Landman et al. 2015) and **BraTS2019** (Bakas et al. 2017). ACDC consists of 200 short-axis cardiac MRI images from 100 cases, with segmentation masks for the left ventricle (LV), myocardium (Myo), and right ventricle (RV). We follow (Liu et al. 2023, 2024; Luo et al. 2022) and split the dataset into train, validation and test sets with a ratio of 70%, 10% and 20% respectively. Synapse consists of abdominal CT images from 30 cases, with eight labeled organs: aorta, gallbladder, spleen, left kidney, right kidney, liver, pancreas, and stomach. Following (Liu et al. 2023, 2024; Chen et al. 2021a), 18 cases (comprising 2212 slices) are used for training, and the remaining 12 cases for testing. BraTS2019 dataset consists of 335 multi-modal brain MRI cases acquired using four sequences (T1, T1CE, T2, and FLAIR), including 259 high-grade and 76 low-grade glioma subjects. Each modality provides 155 axial slices per case. Following standard practice, we train models on four semantic classes: background, edema, non-enhancing tumor, and enhancing tumor, and report performance on three aggregated tumor regions: whole tumor (WT), tumor core (TC), and enhancing tumor (ET). An 80%/20% train/test split is adopted, yielding 267 training and 68 testing subjects. All slices are center-cropped to 160×160 pixels, and the corresponding slices from the four modalities are concatenated along the channel dimension to form multi-modal inputs. As metrics, we adopt the widely-used Dice coefficient (DSC) and 95% Hausdorff Distance (HD) to assess the performance of all models.

### A.2 Implementation details.

We implement our method in PyTorch and all experiments were conducted on a single NVIDIA RTX 4090 GPU equipped with 24 GB of memory. We train all models for up to 40K iterations using the AdamW optimizer with a weight decay of $5 \times 10^{-4}$. The learning rate follows a polynomial schedule, starting at $5 \times 10^{-4}$ for U-Net and $1 \times 10^{-4}$ for the ImageNet-pretrained Swin-UNet. At test time, we average the outputs of the two student networks. Each batch consists of 12 labeled and 12 unlabeled images augmented with flipping, and rotation. $\mathrm{TC}$ in Section 3.4 is measured by the Count-Gap (CG) (Cheng et al. 2025). The projectors ($H_*$) are two-layer MLPs with a shared final layer, and the temperatures $T_1$ and $T_2$ in Equations (3) and (12) are set to 0.25 and 0.1, respectively. We report means and standard deviations of our method's performance over five runs using different random seeds.

**Pixel Tracking during Training** Each pixel of augmented images is identified by a fixed image index and coordinates on a common reference grid, independent of batch order. Rotation, flipping, and scaling parameters are recorded during augmentation and used to map predictions back to this grid. For each unlabeled image, a CPU history bank stores up to t observations of each pixel's predicted classes in both spaces, confidence, and cross-space agreement. The bank is


[*]These authors contributed equally.
[†]Corresponding author: lvyu@sztu.edu.cn, paul.henderson@glasgow.ac.uk.

| | | MT | FixMatch | SaEn | CTS | AD-MT | CCT-R | Ours |
|---|---|---|---|---|---|---|---|---|
| **Train** | ForwardT/image | 2 | 2 | 2 | 2 | 2 | 2 | 2 |
| | BatchT (s)/batch | 0.03 | 0.03 | 0.27 | 0.07 | 0.03 | 0.67 | 0.32 |
| | Params (M) | 1.81/1.81 | 1.81 | 1.85/1.85 | 1.81/27.17 | 1.81/1.81/1.81 | 1.87/27.23 | 1.87/27.23 |
| | GPU Memory (GB) | 1.84 | 2.88 | 2.73 | 3.61 | 2.49 | 7.69 | 6.92 |
| **Test** | InferenceT (s)/case | 0.06 | 0.06 | 0.10 | 0.06 | 0.07 | 0.13 | 0.11 |
| | FLOPs (G)/image | 3.00 | 3.00 | 3.00 | 3.00 | 3.00 | 3.00 | 3.00 |

Table S1: Comparison of the computational cost of various methods.

updated only when the image is sampled; otherwise, it remains unchanged. Once full, the oldest record is overwritten.

### A.3 Hyperparameter Tuning.

To reduce parameter sensitivity, we adopt GT (Luo et al. 2022) to automatically adjust thresholds based on the model's learning state, which outperforms fixed thresholds (Table 5). Other parameters, such as the contrastive temperature (T=0.1) and EMA momentum (m=0.999), follow existing SSL literature. Table S2 shows CC is robust to history queue size $t$ over 50–300. We set $t = 50$ to balance sample coverage and efficiency. The initial values of $\mu_e$ and $\mu_a$ are 0.9, matching typical empirical confidence levels. Regarding other method details, we adopt the dual-network architecture from [30].

### A.4 Baselines.

We compare our proposed method to several recent medical SSL methods: UAMT (MICCAI'19) (Yu et al. 2019), ICT (NNs'22) (Verma et al. 2022), CCT (CVPR'20) (Ouali, Hudelot, and Tami 2020), CPS (CVPR'21) (Chen et al. 2021b), CTS (MIDL'22) (Luo et al. 2022), MCSC (BMVC'23) (Liu et al. 2023), SaEn (ICCV'23) (Wang et al. 2023), AD-MT (ECCV'24) (Zhao et al. 2024), and CCT-R (WACV'25) (Liu et al. 2024). All baselines use SwinUnet (Cao et al. 2021) (Transformer) and/or U-Net (Ronneberger, Fischer, and Brox 2015) backbones, as does our proposed method. Single-model methods including ICT, CCT and SaEn, use a pure U-Net architecture. Dual-model methods are further categorised into two subgroups: UAMT, and CPS employ a UNet-UNet architecture; CTS, MCSC, CCT-R and our proposed methods employ a UNet-SwinUnet architecture; AD-MT uses a three UNet architecture. We also compare against a U-Net trained under full supervision (FS), and another trained with limited supervision *i.e.* only on the labeled subset (LS). Additionally, we evaluate the SOTA fully-supervised methods for each dataset: BATFormer (Lin et al. 2023) on ACDC, nnFormer (Zhou et al. 2021) on Synapse and TransBTS (Wang et al. 2021) on BraTS2019. Adhering to their original configurations for optimizers and batch sizes, we retrained all baseline models and record the best outcome, whether from our retrained versions or as reported in (Luo et al. 2022).

## B Computational Complexity

As shown in Table S1, our method was benchmarked on ACDC using a single RTX 4090 GPU. The added DFS and DARE modules incur minimal overhead. The number of times each image is processed per iteration (ForwardT, 2) is the same for all methods. The training time per batch (BatchT, 0.32s) is close to SaEn (0.27s), and the main cost stems from contrastive loss, which is shared among methods. Parameter count is also comparable to CTS: 1.87M (UNet) / 27.23M (Swin-UNet), matching our baseline setup. The GPU memory increase (6.92 GB) is due to per-pixel queues but does not affect inference speed. The inference time per case (InferT, 0.11s) is comparable to SaEn (0.10s), and the per-image computational cost (GFLOPs, 3.00) is consistent among all methods. The history banks reside in CPU memory, and only the history required for the current batch is transferred to the GPU for computation. For ACDC and a queue capacity of 50, the CPU storage required is 12.94 GB. The history banks and representation-space auxiliary supervision are used exclusively during training; clinical deployment therefore only requires the inference cost of the two-network. Overall, CollaSpace maintains efficiency while offering improved performance.

| Queue size | **1 (1.4%)** | | **3 (5%)** | |
|---|---|---|---|---|
| | DSC↑ | HD↓ | DSC↑ | HD↓ |
| 50 | **85.4** | 2.3 | 88.6 | 1.6 |
| 100 | 84.7 | 2.7 | **88.8** | 1.6 |
| 200 | 84.9 | **2.0** | 88.8 | **1.4** |
| 300 | 85.0 | 3.0 | 88.0 | 1.9 |

Table S2: Hyper-parameter analysis of queue size for computing CC over $t$ iterations in Eq. (6) on ACDC.

## C More Ablation Studies

### C.1 Ablation on Backbone Combinations.

In Table S3, we see that using two different backbones yields superior results. Earlier works, CTS and (Multi-scale cross contrastive learning, BMVC, 2023), have suggested that this stems from effectively leveraging representation learning from the complementary features extracted by both Transformers and CNNs. Notably, even the SwinUnet-SwinUnet architecture performs worse than our UNet-SwinUnet approach, despite having many more parameters.

### C.2 Ablation on Feature Resolution for Representation Supervision.

Our goal is to select pixels based on both confidence and cross-space consistency, which requires high spatial resolution and precise pixel-level semantic alignment. Therefore, we extract features immediately before the prediction head, where the full decoder resolution ($224 \times 224$) is preserved. This design

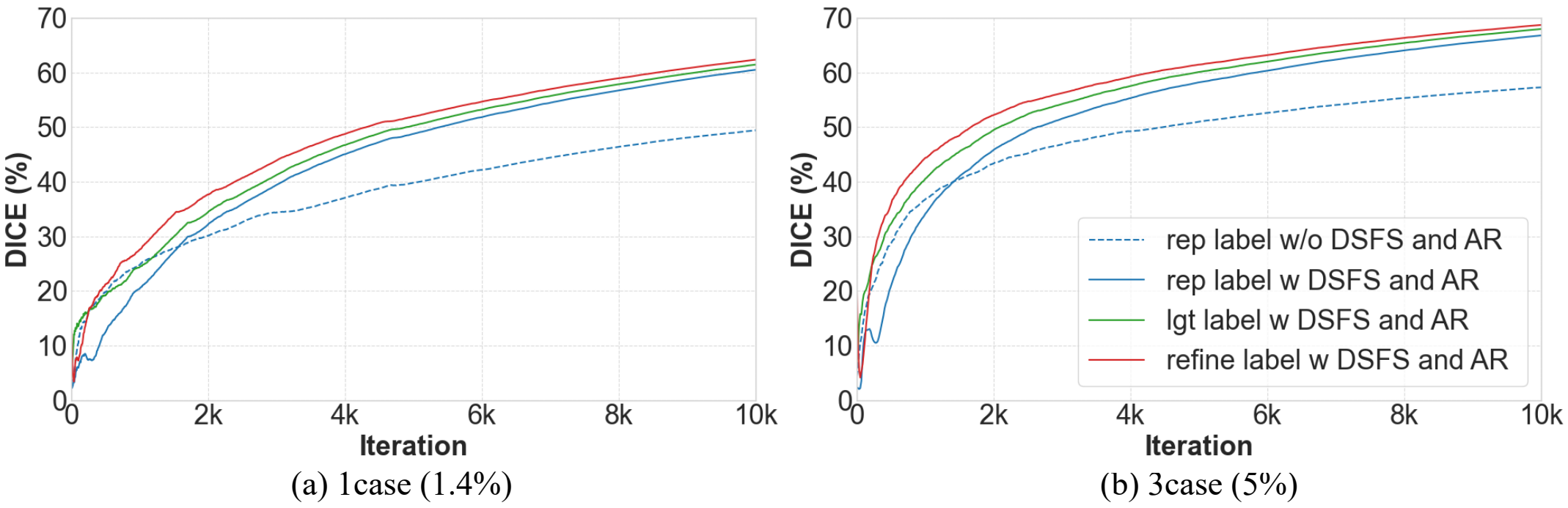


Figure S1: Comparison of representation-space pseudo label quality with and without our method on ACDC with (a) 1 labeled case and (b) 3 labeled cases.

| | | **Trans&Trans** | | **CNN&CNN** | | **CNN&Trans** | |
|---|---|---|---|---|---|---|---|
| | | DSC↑ | HD↓ | DSC↑ | HD↓ | DSC↑ | HD↓ |
| ACDC | 3 (5%) | 85.0 | 2.4 | 83.4 | 7.2 | **88.8** | **1.8** |
| | 1 (1.4%) | 67.2 | 11.2 | 72.2 | 15.4 | **85.1** | **2.7** |
| Synapse | 4 (20%) | 70.7 | 26.3 | 65.6 | 45.2 | **73.2** | **19.2** |
| | 2 (10%) | 62.2 | 38.6 | 54.3 | 52.7 | **66.7** | **27.1** |

Table S3: Ablation on choice of network architectures, on ACDC and Synapse.

| **Feature Layer** | **1 (1.4%)** | | **3 (5%)** | |
|---|---|---|---|---|
| | DSC↑ | HD↓ | DSC↑ | HD↓ |
| $28 \times 28$ | 82.3 | 3.1 | 87.4 | 2.9 |
| $56 \times 56$ | 82.7 | 3.8 | 88.3 | **1.6** |
| $224 \times 224$ | **85.1** | **2.7** | **88.8** | 1.8 |

Table S4: Experimental analysis of representation-space pseudo-label generation from different intermediate feature layers on ACDC.

enables accurate consistency measurement at the pixel level. In contrast, using intermediate decoder features (e.g., at 56×56 or 28×28 resolution) requires upsampling. This degrades label quality, for instance, dropping the 1-case DSC from 85.1% to 82.3% (Table S4), and causes a spatial mismatch with the full-resolution logit-based confidence.

## C.3 Benefit of Our Consistency-Based Modules Applied on Different Baselines.

Our main experiments build on CTS; however to show the wide applicability of our approach, we measure performance when it is integrated with alternative SSL baselines (Table S5). We include MT, a classic teacher-student framework with two U-Nets and CPS, a student-student framework with two cross-teaching U-Nets. With each baseline, we measure the benefit of adding PCL and RS only, and MP in conjunction with DFS and DARE (*MP + DFS + DARE* row). Our consistency-derived modules boost all baselines, especially with 1 labeled case. Notably, CTS equipped with our modules remains the top performer, which is why we selected it as our primary backbone. This suggests our consistency strategies are particularly effective when combined with the CNN-Transformer architecture, which successfully leverages the complementary advantages of both models.

| **Methods** | | **1 (1.4 %)** | | **3 (5 %)** | |
|---|---|---|---|---|---|
| | | DSC↑ | HD↓ | DSC↑ | HD↓ |
| MT | baseline | 30.0 | 57.9 | 56.6 | 34.5 |
| | +PCL+RS | 50.3 | 42.9 | 69.6 | 12.6 |
| | +PCL+RS+MP+DFS+DARE | **52.5** | **42.2** | **73.1** | **8.3** |
| CPS | baseline | 33.7 | 38.7 | 60.3 | 25.5 |
| | +PCL+RS | 65.2 | **12.2** | 78.3 | **3.8** |
| | +PCL+RS+MP+DFS+DARE | **72.2** | 15.4 | **83.4** | 7.2 |

Table S5: Comparisons with other methods combined with ours method.

## C.4 Effectiveness of Our Consistency-Based Modules on Representation based Pseudo Labels.

We compare Dice scores across different pseudo-label sources (w and w/o our DFS and DARE) during early training (up to 10k Iterations), and Figure S1 clearly show the final quality of refine, rep and logit label with our strategies. On the 1 labeled case, rep labels improve from 48% to 60% Dice after applying DFS and DARE. Further, the refined labels achieve 63% Dice, outperforming both individual sources. A similar trend holds under the 3 labeled case setting. These results indicate that our method not only mitigates early representation noise, but also gradually improves feature reliability.

## C.5 Consistency Count (CC) vs. Generic Temporal Aggregation within One Space.

We evaluate the generic temporal smoothing strategy in Table S6; this shows a performance drop of 10% vs our approach in most settings. CC not only learns the temporal information from history, but also aggregates knowledge through two-space agreement, adaptively extracting features from both spaces.

| | 10% | | 5% | | 1.4% | |
|---|---|---|---|---|---|---|
| | DSC↑ | HD↓ | DSC↑ | HD↓ | DSC↑ | HD↓ |
| logit smoothing | 87.6 | 2.3 | 79.8 | 2.2 | 79.4 | **2.1** |
| Ours | **90.7** | **1.6** | **88.8** | **1.8** | **85.1** | 2.7 |

Table S6: Results with logit smoothing on ACDC.

| **Methods** | **1 (1.4%)** | | **3 (5%)** | | **7 (10%)** | |
|---|---|---|---|---|---|---|
| | DSC↑ | HD↓ | DSC↑ | HD↓ | DSC↑ | HD↓ |
| CGMatch, Dice loss | 56.5 | 18.5 | 72.5 | 4.2 | 88.6 | 4.8 |
| CGMatch, GCE loss | 59.0 | 15.1 | 70.9 | 4.1 | 88.8 | 3.4 |
| Ours, GCE loss w/o DARE | 60.0 | 6.7 | 84.7 | **1.7** | 89.7 | 4.2 |
| Ours, GCE loss & DARE | 64.7 | 8.7 | 86.1 | 3.0 | 90.3 | 1.8 |
| Ours, Dice loss & DARE | **85.1** | **2.7** | **88.8** | 1.8 | **90.7** | **1.6** |

Table S7: GCE vs. DARE for Ambiguous set on ACDC.

## C.6 Consistency Count (CC) vs. Count-Gap (CG).

CG operates on a single logit space, hence is prone to confirmation bias: persistent errors can be stable, but this stability is misleading and does not imply correctness. Our CC instead tracks long-term agreement between logits and representations. This filters “stably wrong" predictions by requiring semantic (lgt) and structural (rep) consensus over time. Pixels are marked as reliable only when these independent measures show persistent cross-space alignment. Table 6 shows even pseudo-labels from a noisy representation space provide significant guidance. Figure 6 shows both SaEn (instantaneous) and CG (single-space) underperform our CC significantly in noisy early training. Since CC is defined by cross-space agreement, removing representation supervision would change the mechanism itself. Table S7 shows a direct adaptation of CG for segmentation is worse than ours (59% vs. 85% DSC on 1 labeled case).

## C.7 Dual-space Adaptive Refinement (DARE) vs. GCE.

CGMatch uses GCE to merely “tolerate" noise in the ambiguous set. Our DARE actively improves pseudo-label quality by fusing cues from both spaces based on their reliability scores. See last 3 rows of Table S7—while using GCE loss significantly lowers our performance (64.7% DSC), removing DARE leads to a further 4.7% decline, showing its importance. Furthermore, a substantial +11.1% Dice gain is obtained in data-scarce scenarios (1 labeled case) versus using logit labels alone in Table 6.

## C.8 Effectiveness of CC History Length

Our CC metric is defined as the mean agreement between the two spaces over a history of past iterations. We analyze the sensitivity to the length of this history, testing different window sizes $t$ for the calculation. As shown in Table S2, performance remains highly stable for window sizes ranging from 50 to 300, with only minimal differences in DSC and HD. This indicates that our method is not sensitive to the precise history length, and a reasonably large window is sufficient for robust consistency estimation.

| **Methods** | **1 (1.4%)** | | **3 (5%)** | | **7 (10%)** | |
|---|---|---|---|---|---|---|
| | DSC↑ | HD↓ | DSC↑ | HD↓ | DSC↑ | HD↓ |
| Clustering | 54.5 | 20.6 | 81.0 | 11.6 | 88.9 | 4.1 |
| Mean | **82.8** | **3.7** | **87.6** | **2.6** | **90.4** | **1.7** |

Table S8: Comparison of different prototype generation methods on ACDC with 1, 3, and 7 labeled cases under prototype-based contrastive learning.

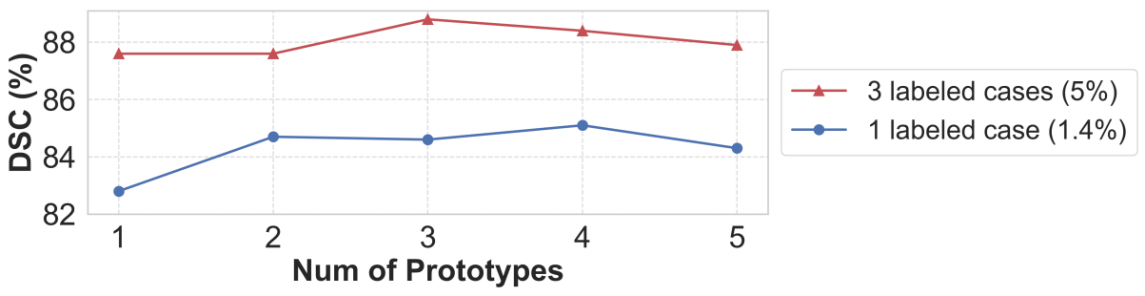



Figure S2: Comparison of our method with different numbers of contrastive class prototypes on ACDC.

## C.9 Effectiveness of Prototype Generation Methods

**Prototype Quantity** We investigated the optimal number of prototypes in Equation 2 in main text. Prototypes utilize labels and pseudo-labels, filtering the latter via progressive confidence thresholds based on $K$ (e.g., $> 0.6$ to $> 0.95$ for $K = 5$; down to $> 0.7$ for $K = 1$). We use 128-dimensional embeddings, following common practice in contrastive representation learning (e.g., $PC^2$Seg, ICCV 2021; PCL, ICLR 2021; CCT-R, WACV 2025; and CAC, CVPR 2021). Specifically, we L2-normalize pixel features and prototypes, compute their cosine similarities, and take the maximum similarity across prototypes of each class as its prediction score. A class-wise softmax with temperature 0.25 converts these scores into a probability distribution, which is used for Dice loss, while its argmax provides the representation-space pseudo-label. This hierarchical partitioning maintains prototype diversity by capturing distinct semantic regions across confidence intervals. As shown in Figure S2, performance stabilizes and peaks when using three prototypes per class, which we therefore adopt as our default setting.

**Prototype Generation** We also analyzed two methods for generating class prototypes: online clustering (Zhou et al. 2022) and our chosen feature averaging approach. The results in Table S8 show that feature averaging consistently and significantly outperforms clustering across all supervision levels (1, 3, and 7 labeled cases). The performance gap is most pronounced in the lowest data regime (+28.3% DSC with 1 labeled case) and narrows as more supervision is available, highlighting the instability of clustering when labels are scarce. We attribute this difference to the clustering method’s sensitivity to noisy pseudo-labels. Early-stage errors in its initial prototypes can be amplified through the iterative assignment process, leading to incorrect cluster formation. In contrast, our feature averaging method is more robust as it directly computes prototypes from high-confidence predictions and stabilizes them over time with an EMA, making it better suited for low-supervision scenarios. By grouping high-confidence predictions across confidence intervals, our

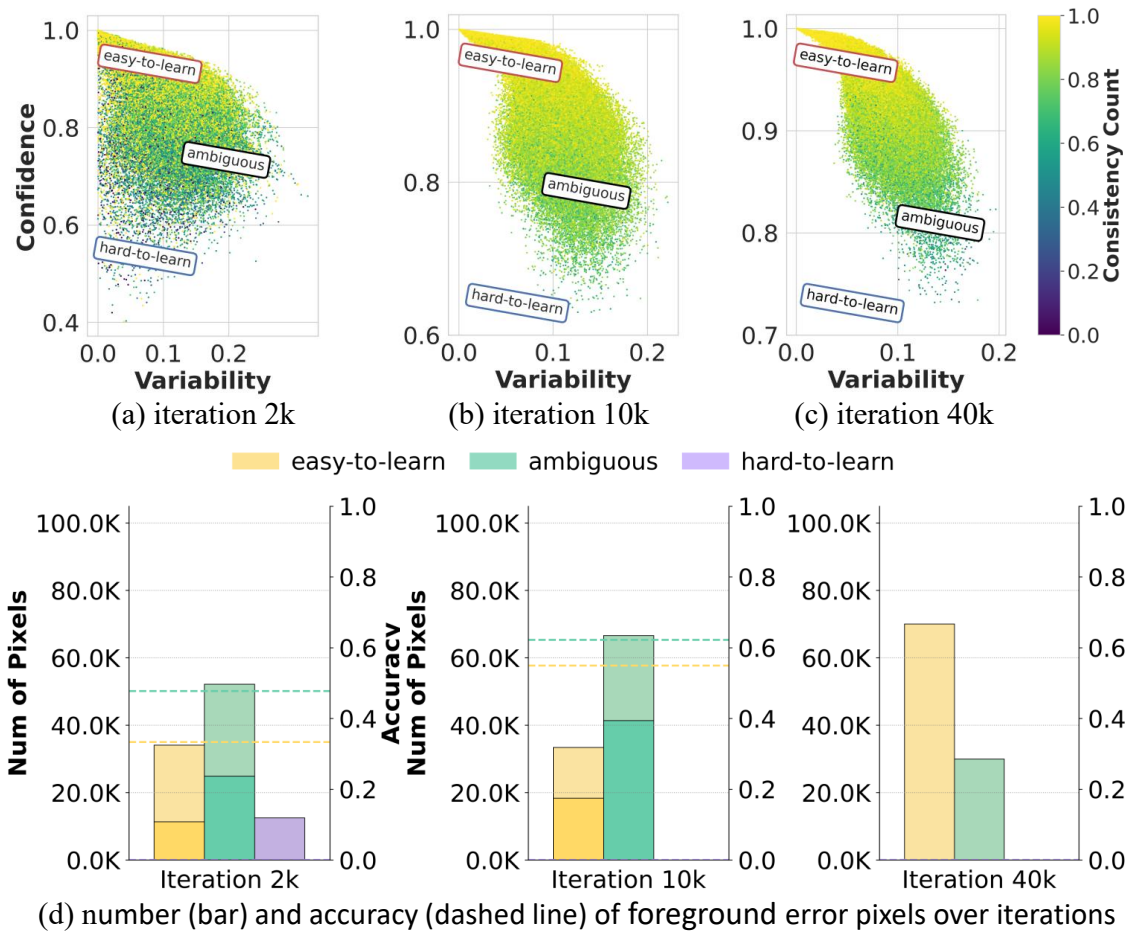


Figure S3: Error pixel maps of CollaSpace on ACDC with 3 labeled cases. (a)–(c) show pixel migration in the confidence–variability space at different iterations. (d) presents category-wise foreground pixel counts (light bars), correct predictions (dark bars), and accuracy (dashed lines) at the same iterations.

approach maintains prototype diversity while avoiding clustering's inherent noise amplification, especially in extreme low-label regimes.

| **Method** | **Encoder** | 1/16(92) | 1/8(183) | 1/4(366) | 1/2(732) |
|---|---|---|---|---|---|
| *Image size: 321, Batch size: 16* | | | | | |
| LS | RN-50 | 44.0 | 52.3 | 61.7 | 66.7 |
| $PC^2$Seg | RN-50 | <u>56.9</u> | 64.6 | 67.6 | 70.9 |
| UniMatch | RN-50 | **71.9** | <u>72.5</u> | <u>76.0</u> | **77.4** |
| CollaSpace | RN-50/SegFormer | **71.9** | **75.4** | **76.9** | <u>77.1</u> |
| *Image size: 322, Batch size: 8* | | | | | |
| UniMatch-V2 | DINOv2-S | <u>83.4</u> | <u>84.9</u> | **85.7** | <u>85.9</u> |
| CollaSpace | DINOv2-S | **84.9** | **85.1** | <u>85.3</u> | **86.4** |

Table S9: Results on **Pascal VOC 2012** at different levels of supervision

## C.10 Limitations and Failure Cases

We visualize failure pixels in Figure S3; note that compared with Figure 7 in the main paper, CC of most samples is low, especially for the ambiguous set (c) indicating representation divergence in both spaces. We conclude two limitations: 1) if the model prediction is incorrect with high confidence, the DFS and DARE are unable to correct it as it has been assigned to the easy set; 2) for ambiguous pixels, DARE may still fail when both logit and representation spaces provide misleading cues, particularly when incorrect predictions persist over time. Future works could resolve this by setting the easy threshold higher late in training (to restrain high-confidence incorrect predictions).

# D Application to Non-Medical Domains: Natural Images and Remote Sensing

## D.1 Experimental Setup

**Datasets** We evaluate our framework on three widely used datasets, for natural image segmentation and for remote sensing change detection. **Pascal VOC 2012** (Everingham et al. 2015) is a standard dataset for natural image segmentation, object detection and localization. We use the segmentation annotations from the SBD (Hariharan et al. 2011), yielding a total of 10,582 training images. **WHU-CD** (Ji, Wei, and Lu 2018) is a building change detection dataset which covers two temporal snapshots of the same geographic area. It provides high-resolution aerial images containing 12,796 buildings in April 2012 and 16,077 buildings in April 2016, all georectified to within 1.6-pixel accuracy and accompanied by pixel-level binary change masks. A typical framework for remote sensing change detection is illustrated in Figure S4. **LEVIR-CD** (Chen and Shi 2020) is another large-scale remote sensing benchmark for binary change detection, focusing on urban building changes. It contains 637 very-high-resolution (0.5 m/pixel) Google Earth image pairs of size 1,024×1,024, acquired over 20 different regions of Texas between 2002 and 2018.

**Metrics** Following UniMatch (Yang et al. 2023), we adopt mean-IoU to benchmark natural image segmentation performance, and changed-class IoU (cIoU) and overall accuracy (OA) to benchmark remote sensing interpretation.

**Baselines** For natural image segmentation we compare with $PC^2$Seg (Zhong et al. 2021), UniMatch (Yang et al. 2023) both of them adopt the ResNet-50 as backbone, as well as UniMatch-V2 (Yang, Zhao, and Zhao 2025) which employs a DINOv2 (Oquab et al. 2023) backbone. We also compare against the highest-performing supervised method on each training setting (denoted SupBaseline). For remote sensing interpretation, we compare with S4GAN (Mittal, Tatarchenko, and Brox 2019), SemiCDNet (Peng et al. 2020), SemiCD (Bandara and Patel 2022), UniMatch (Yang et al. 2023) and UniMatch-V2 (Yang, Zhao, and Zhao 2025).

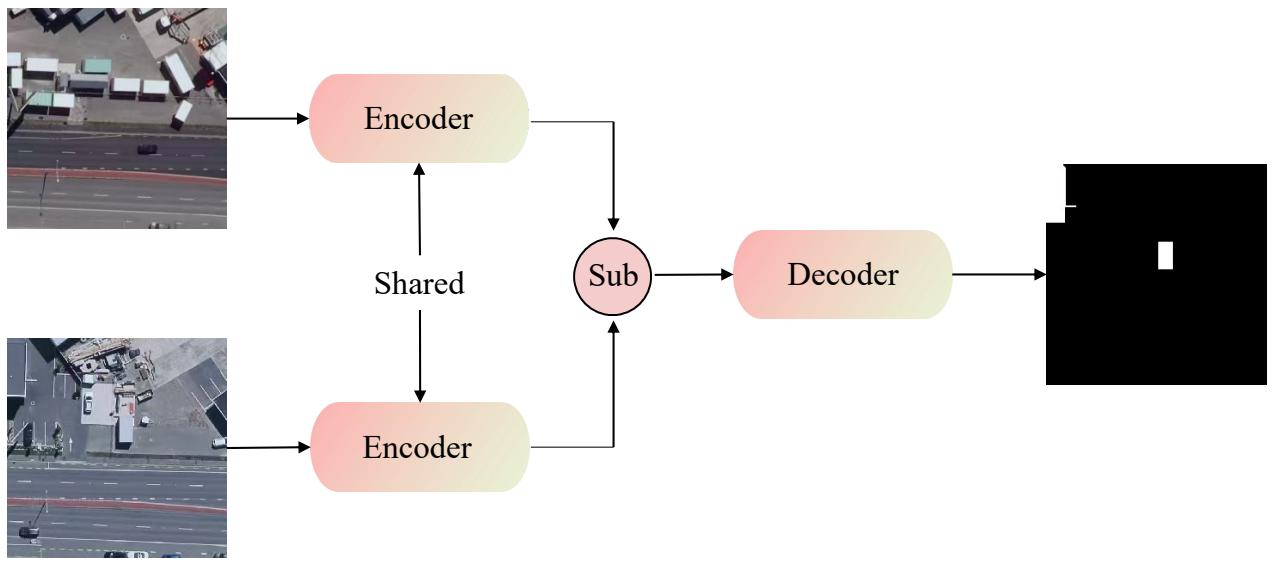


Figure S4: A typical framework in change detection task. Features extracted by the encoder are subtracted to be fed into the decoder.

**Implementation details** We train all models for up to 80 epochs using SGD for VOC 2012 and AdamW for the remote

| Method | **WHU-CD** | | | | **LEVIR-CD** | |
| --- | --- | --- | --- | --- | --- | --- |
| | 5% | 10% | 20% | 40% | 20% | 40% |
| S4GAN | 18.3 / 96.69 | 62.6 / 98.15 | 70.8 / 98.60 | 76.4 / 98.96 | 73.4 / 98.51 | 75.4 / 98.62 |
| SemiCDNet | 51.7 / 97.71 | 62.0 / 98.16 | 66.7 / 98.28 | 75.9 / 98.93 | 74.3 / 98.58 | 75.5 / 98.63 |
| SemiCD | 65.8 / 98.37 | 68.1 / 98.47 | 74.8 / 98.84 | 77.2 / 98.96 | 76.2 / 98.68 | 77.2 / 98.72 |
| SupBaseline | 54.1 / 97.56 | 60.9 / 97.86 | 68.4 / 98.34 | 76.2 / 98.87 | 77.6 / 98.79 | 80.5 / 98.94 |
| UniMatch (R-50) | 80.2 / 99.15 | 81.7 / **99.22** | 81.7 / 99.18 | 85.1 / 99.35 | 81.7 / 99.02 | 82.1 / 99.03 |
| UniMatch-V2 (R-50) | 81.3 / 99.05 | **82.1** / 99.03 | **83.0 / 99.24** | 83.3 / 99.08 | 83.0 / 99.24 | **87.3** / 99.28 |
| CollaSpace (Ours) | **81.8 / 99.16** | 81.9 / 99.20 | 82.9 / 99.21 | **85.3 / 99.36** | **84.0 / 99.33** | 86.6 / **99.37** |

Table S10: Results on **WHU-CD** and **LEVIR-CD** at different levels of supervision (cIoU / OA).

sensing datasets, with a weight decay of $5 \times 10^{-4}$. We use ResNet-50 backbone for CNN branch and SegFormer for Transformer branch. The learning rate follows a polynomial schedule, starting at $1 \times 10^{-3}$ for ResNet-50 backbone and SegFormer, and $1 \times 10^{-5}$ for DINOv2 backbone. The projector's structure is the same as for the medical setting, with different learning rates for natural image ($5 \times 10^{-3}$) and remote sensing image ($5 \times 10^{-5}$). We take center crops to match the different resolutions of each dataset. The training resolution for natural image experiments is 321, and 256 for remote sensing with batch size 16. We report performance on the validation set, following the baselines. For fair comparison, we re-train UniMatch-V2 in our experimental setting, 322 image resolution (the closest size accepted by DINOv2), 8 batch size, 80 epochs. All experiments are trained on a single NVIDIA RTX A6000 GPU with 48 GB of memory.

## D.2 Results on Pascal VOC 2012

We evaluate our approach and baselines on four different supervision settings: 92, 183, 366, 732 labeled images, corresponding to 1/16, 1/8, 1/4, 1/2 of the whole dataset. Results are given in Table S9. For the ResNet-50 backbone, our method achieves stronger results on 1/8 and 1/4 settings compared with all baselines, while it matches the state-of-the-art UniMatch at 1/16 and remains competitive at 1/2. For the DINOv2 backbone, our model surpasses the latest UniMatch-V2 on 1/16, 1/8 and 1/2 settings by 1.8%, 0.2% and 0.6% respectively, and achieves comparable results on the 1/4 setting. We visualize the segmentation results in Figure S5.

## D.3 Results on WHU-CD and LEVIR-CD

We evaluate our approach and baselines on different supervision settings for the remote sensing tasks. Following UniMatch-V2 (Yang, Zhao, and Zhao 2025), we use 5%, 10%, 20% and 40% labeled data from WHU-CD, and 20% and 40% labeled data from LEVIR-CD. Results are given in Table S10. Our method achieves top performance on the 5% and 40% settings for WHU-CD achieving 0.6% and 0.2% improvements on changed-class IoU respectively, and 20% setting for LEVIR-CD, outperforming the SOTA UniMatch-V2 by 1.2% on changed-class IoU. We also get competitive results to SOTA on other settings and significantly higher than other models.

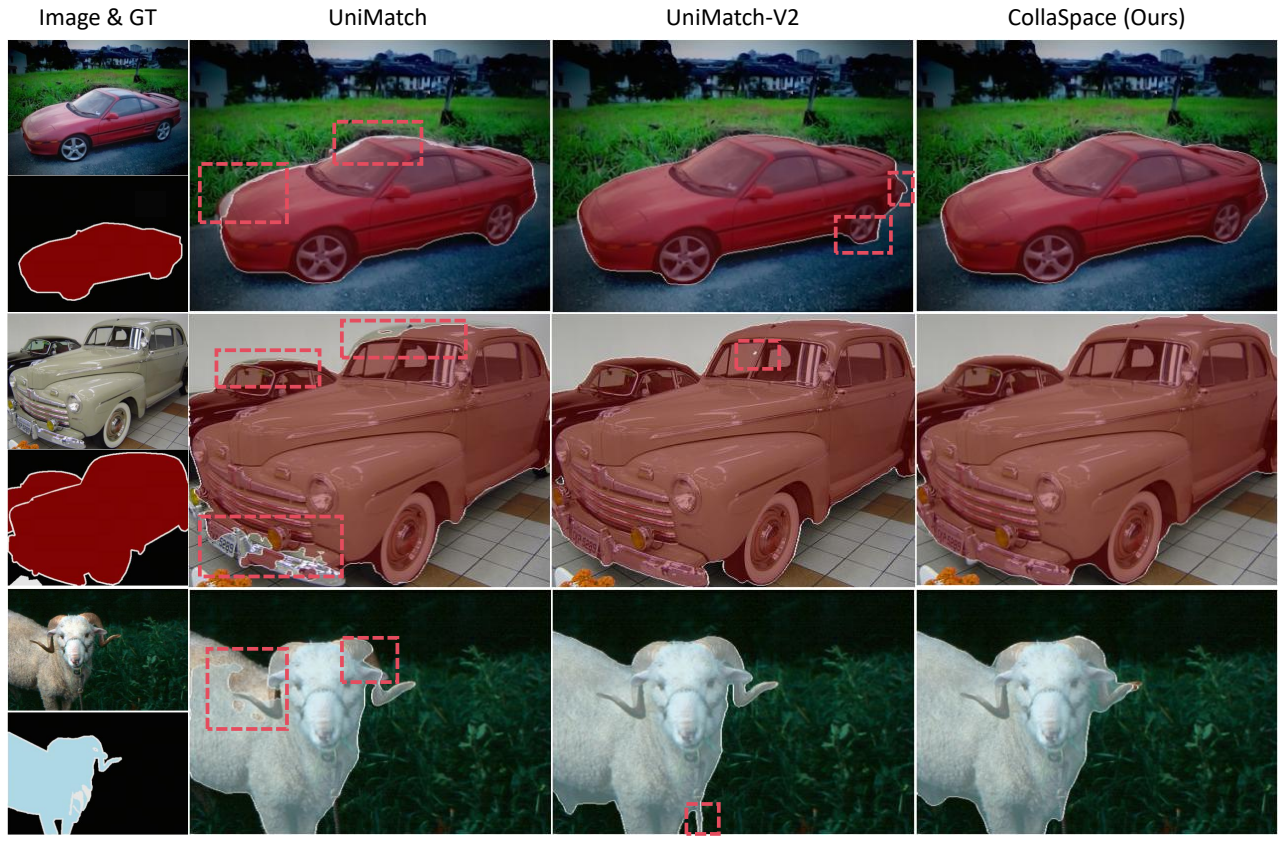


Figure S5: Comparison of segmentation results on Pascal VOC dataset.



\end{document}